\RequirePackage{fix-cm}
\documentclass[10pt,twocolumn,letterpaper]{article}

\usepackage{gam-preprint}

\usepackage{amsmath}
\usepackage{amssymb}
\usepackage{booktabs}
\usepackage{tabularx}
\usepackage{placeins}
\usepackage{bm}
\usepackage{graphicx}
\usepackage{multirow}
\usepackage{colortbl}
\usepackage[skins]{tcolorbox}

\definecolor{linkBlue}{rgb}{0.21,0.49,0.74}
\definecolor{mlBlue}{HTML}{526D8B}
\definecolor{mlTeal}{HTML}{000000}
\definecolor{mlInk}{HTML}{000000}
\definecolor{mlMuted}{HTML}{000000}
\definecolor{mlRule}{HTML}{C8D0D6}
\definecolor{mlBaseBg}{HTML}{EFF3F8}
\definecolor{mlOursBg}{gray}{0.92}
\definecolor{mlDeltaBg}{gray}{0.96}
\newcommand{\mlbest}[1]{\textcolor{black}{\underline{\textbf{#1}}}}
\newcommand{\mlsecond}[1]{\textcolor{black}{#1}}

\newcommand{\mltoprule}{\arrayrulecolor{mlBlue}\toprule\arrayrulecolor{mlRule}}
\newcommand{\mlbottomrule}{\arrayrulecolor{mlBlue}\bottomrule}
\usepackage[pagebackref,breaklinks,colorlinks,allcolors=linkBlue]{hyperref}
\AtBeginEnvironment{table}{\hypersetup{allcolors=black}}
\AtBeginEnvironment{table*}{\hypersetup{allcolors=black}}

\newcommand{\OURS}{GAM}
\newcommand{\R}{\mathbb{R}}

\newcommand{\parahead}[1]{\par\addvspace{3pt}\noindent\textbf{#1}}

\urldef{\projecturl}\url{https://groundanymoment.github.io/}
\title{\bfseries Now You See It, Now you Ground It:\\ Temporal Grounding with Vision-Language Models}
\date{}
\author{%
    Zhengyu Hu\quad
    Jieyu Zhang\thanks{\textbf{Project Leader}}\quad
    Ziqi Gao\quad
    Ranjay Krishna\quad
    Radha Poovendran\\[6pt]
    {\normalsize University of Washington}\\[3pt]
    {\small \projecturl}%
}

\makeatletter
\apptocmd{\@maketitle}{%
    \begingroup
    \centering
    \includegraphics[width=1.0\textwidth]{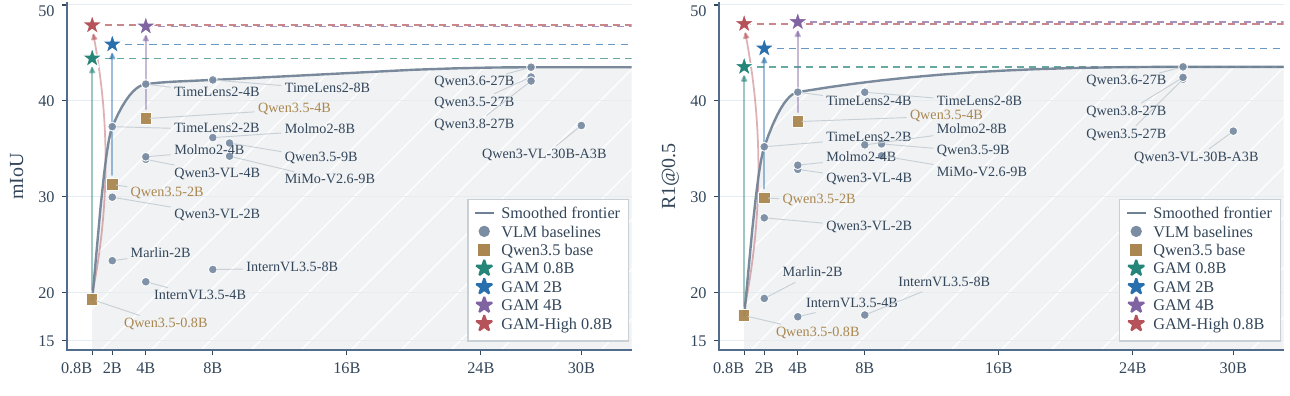}\par
    \captionsetup{skip=4pt,hypcap=false}
    \captionof{figure}{\textbf{Parameter Efficiency.} Grounding performance across nine benchmarks (mIoU, left; R1@0.5, right) versus model size for \OURS{} and VLM baselines. Arrows show gains over the corresponding Qwen3.5 base models in percentage points.}
    \label{fig:model_size_performance}
    \par\vspace{8pt}
    \endgroup
}{}{\PackageError{ground-any-moment}{Could not append the opening figure}{}}
\makeatother

\begin{document}

\setcounter{footnote}{1}
\maketitle

\begin{abstract}

Temporal video grounding requires identifying the boundaries of events described by natural-language queries, including multiple occurrences of the same event. Existing approaches either predict structured intervals from separately extracted video and language features or leverage pretrained vision--language models (VLMs) to generate timestamps autoregressively. Neither fully combines joint multimodal understanding with explicit temporal localization. 
We introduce \OURS{} (\textbf{Ground Any Moment}), a framework that turns pretrained VLMs into structured temporal grounders through three technical innovations. First, learnable moment slots are jointly contextualized with video and language tokens within the pretrained backbone, enabling parallel prediction of event boundaries and frame-level membership. Second, an IoU-aware training objective combines boundary, membership, and localization-quality supervision, while multi-scale anchor-guided assignment supports events of different durations and repeated occurrences. 
Third, we investigate high-resolution video encoding that preserves spatial information. Across nine benchmarks and 27 baselines, \OURS{} 0.8B achieves 44.4 average mIoU, outperforming Qwen3.6-27B with 33$\times$ fewer parameters and 11.5$\times$ fewer inference FLOPs. IoU-aware supervision improves average mIoU by 9.1 points, while preserving spatial information enables \OURS{}-High 0.8B to reach 47.9 mIoU, matching our 4B model with one-fifth of its parameters. 

\end{abstract}

\section{Introduction}
\label{sec:introduction}

Understanding \textit{what} happens in a video is different from knowing precisely \textit{when} it happens. Consider a video of someone assembling furniture. A vision--language model (VLM) might correctly recognize that a person tightens a screw, but locating that action requires determining when tightening begins and ends, distinguishing it from the surrounding assembly steps, and finding each occurrence if multiple screws are tightened. This is the goal of temporal video grounding: given a video and a natural-language query, identify the intervals in which the described event occurs~\citep{Gao2017TALLTA,Hendricks2017LocalizingMI}.

Existing approaches to temporal grounding face complementary limitations. Specialized grounders explicitly predict intervals but typically rely on separately extracted video and language features, limiting joint multimodal reasoning during localization~\citep{Lei2021QVHighlightsDM,Moon2023CorrelationguidedQC,Jang2023KnowingWT,Cao2024FlashVTGFL,Ding2026RetrievingAR}. In contrast, pretrained VLMs leverage rich multimodal representations but generate timestamps autoregressively, without explicitly modeling candidate intervals, their boundaries, or localization confidence~\citep{Zhang2025TimeLensRV,Zheng2026OmniVTGAL,Zhu2026TimeLens2GV}. 
Both may also discard fine-grained visual evidence needed for precise localization. These limitations raise three questions: How can candidate moments be represented within a pretrained VLM? How can they predict precise boundaries and confidence? And how much spatio-temporal information must be preserved to accurately localize events?

We introduce \OURS{} (\textbf{Ground Any Moment}), a framework that turns pretrained VLMs into structured temporal grounders (Fig.~\ref{fig:framework}). Our approach combines three technical ideas: query-conditioned moment slots that are refined within the pretrained backbone, structured localization training objectives, and high-resolution video encoding.

First, we introduce learnable \textit{moment slots} that represent candidate event occurrences directly within the VLM. Rather than generating timestamps autoregressively or predicting intervals from separately extracted features, we jointly contextualize moment slots with video and language tokens. Each slot predicts three complementary temporal signals: start boundaries, end boundaries, and frame-level membership. Together, these predictions enable parallel localization of multiple events, with membership evidence providing confidence in each predicted interval.

Second, we introduce an \textit{IoU-aware training objective} that teaches the model not only where events occur, but how accurately they are localized. We combine boundary and frame-membership supervision with a quality-aware presence loss that ties candidate confidence to temporal overlap with ground truth. We further use a \textit{multi-scale anchor-guided assignment} to further supervise moments of different durations and support multiple occurrences of the same event.

Finally, we investigate \textit{spatial information preservation} during joint video--language encoding. The standard architecture pools spatial features before the VLM backbone for efficiency, whereas \OURS{}-High retains full spatial features throughout multimodal contextualization and pools them afterward. This allows fine-grained visual evidence to interact with the language query and moment slots before spatial compression, providing an alternative to increasing model capacity for improving temporal localization.

We evaluate \OURS{} against 27 baselines across nine benchmarks covering single- and multi-moment grounding. Remarkably, \OURS{} 0.8B achieves 44.4 average mIoU, exceeding Qwen3.6-27B with 33$\times$ fewer parameters and 11.5$\times$ fewer inference FLOPs. Scaling to 4B improves performance to 47.8 mIoU. Our ablations show that IoU-aware confidence supervision improves average mIoU by 9.1 points over binary presence targets. Preserving spatial information provides another substantial improvement: \OURS{}-High 0.8B reaches 47.9 mIoU, matching the 4B model with one-fifth of its parameters. Our results demonstrate that pretrained VLMs can be adapted into accurate temporal grounders through structured moment prediction, localization-aware confidence, and richer visual representations.

\vspace{-2mm}
\section{Related Work}
\label{sec:related_work}

\parahead{Grounding Models.}\label{sec:related_grounding_models}
Visual grounding links language to visual regions, with methods ranging from specialized detectors and segmenters to pretrained VLMs. MDETR and Grounding DINO fuse visual and language features for region prediction~\citep{Kamath2021MDETRM,Liu2023GroundingDM}, while SAM3 supports concept-prompted segmentation~\citep{Carion2025SAM3S}. Pretrained VLMs combine localization with instruction following and grounded language generation~\citep{Bai2025Qwen25VLTR,Rasheed2023GLaMMPG}, and Molmo2 extends these capabilities to video pointing and tracking~\citep{clark2026molmo2openweightsdata}. Contrastive Region Guidance~\citep{Wan2024CRG} improves region selection by contrasting predictions from original and region-masked images. ConCor-1~\citep{Zhang2026VisionLanguageGA} contextualizes bridge tokens within a pretrained VLM to predict text masks, image masks, and correspondence presence. Our moment slots similarly represent grounding candidates within the backbone, but predict temporal boundaries and frame membership.

\parahead{Video Temporal Grounding.}\label{sec:related_video_temporal_grounding}
Video temporal grounding localizes events described by language, using specialized temporal models or pretrained VLMs. Early methods retrieve video segments or predict temporal boundaries~\citep{Gao2017TALLTA,Hendricks2017LocalizingMI,Zhang2020SpanbasedLN}. Moment-DETR uses learned decoder queries to predict interval sets from extracted video and text features~\citep{Lei2021QVHighlightsDM}, with later models improving query conditioning and temporal fusion~\citep{Moon2023CorrelationguidedQC,Jang2023KnowingWT,Cao2024FlashVTGFL}. Among VLM-based methods, SeViLA selects query-relevant keyframes for question answering~\citep{Yu2023SeViLA}, while TimeRefine combines autoregressive offset refinement with an auxiliary localization loss~\citep{Wang2026TimeRefine}. Other approaches improve timestamp generation through data curation, self-correction, and temporally grounded reasoning~\citep{Zhang2025TimeLensRV,Zheng2026OmniVTGAL,Zheng2026TemporalAwareRO}. Multi-moment grounding extends retrieval to complete interval sets~\citep{Ding2026RetrievingAR,Xu2026TowardsOT}, with TimeLens2 using multi-span supervision and interval-set rewards~\citep{Zhu2026TimeLens2GV}. To preserve visual detail efficiently, R$^2$-Tuning~\citep{Liu2024R2TuningEI} aggregates spatial features across CLIP layers, while SMORE~\citep{Jeon2026SeeMS} combines query-aware importance modulation with adaptive frame compression. \OURS{} jointly contextualizes candidate moments with video and language, supervising boundaries and frame membership while calibrating confidence to temporal IoU.

\section{Ground Any Moment}
\label{sec:method}

\begin{figure*}[t]
    \centering
    \includegraphics[width=1.0\textwidth]{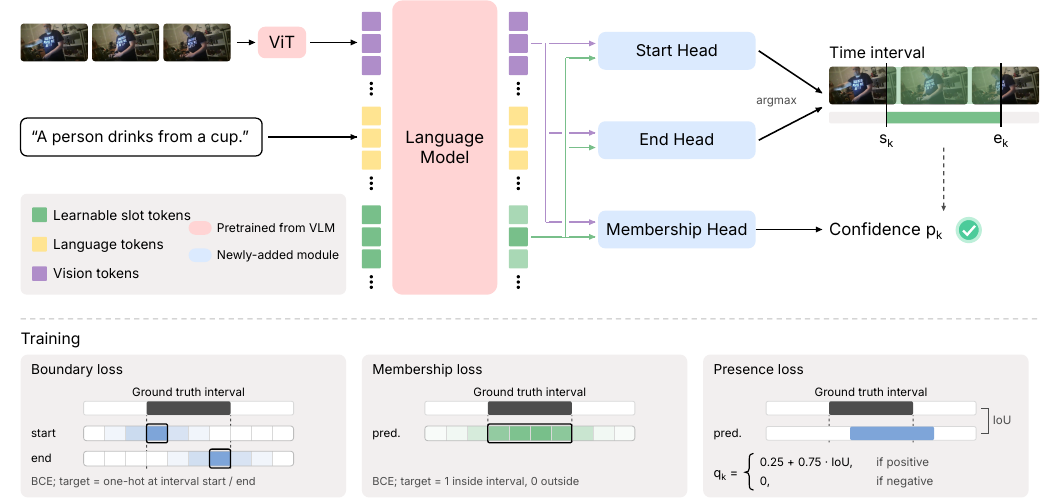}
    \caption{\textbf{Overview of \OURS{}.} Video, language, and learnable moment slots are contextualized within a pretrained VLM. Each slot predicts start, end, and frame-membership logits, which determine a candidate interval and its confidence. Training combines boundary, membership, and IoU-aware presence supervision. \OURS{}-High differs from the standard model by moving spatial pooling after the VLM backbone.}
    \label{fig:framework}
\end{figure*}

\OURS{} adapts a pretrained VLM for temporal grounding through three components (Fig.~\ref{fig:framework}): \emph{query-conditioned moment slots} that represent candidate events within the backbone, \emph{structured localization objectives} that supervise boundaries and localization-aware confidence, and \emph{high-resolution video encoding} that preserves spatial evidence during multimodal contextualization. The model predicts a set of scored intervals in one forward pass, without generating timestamps as text.

\subsection{Query-Conditioned Moment Slots}
\label{sec:architecture}

\parahead{Task formulation.}
Given a video $V$ of duration $d$ and a language query $q$, temporal grounding predicts a set of matching intervals $\widehat{\mathcal{Y}}=\{I_i^{\mathrm{sec}}\}_{i=1}^{\widehat J}$. We operate on $T$ temporal positions, with position $t\in\{0,\ldots,T-1\}$ representing the time cell $[td/T,(t+1)d/T)$. We refer to these positions as frames and represent intervals as inclusive spans $[s,e]$, where $0\leq s\leq e<T$. Rather than predicting the number of occurrences in advance, \OURS{} produces $K$ candidate moments and selects a variable-size subset at inference.

\parahead{Moment representations.}
A frozen visual encoder extracts video features $\bm{X}\in\mathbb{R}^{T\times L\times D}$, where each temporal position has $L$ spatial tokens of width $D$. These features are cached during training. In the standard architecture, a trainable spatial pooler uses $R$ learned attention queries to summarize the spatial features at each position, yielding $\bm{P}\in\mathbb{R}^{T\times R\times D}$. The same pooler parameters are used across temporal positions. The language query is represented by token embeddings $\bm{Q}\in\mathbb{R}^{Q\times D}$. We introduce $K$ learnable moment slots $\bm{U}^{m}\in\mathbb{R}^{K\times D}$, each providing a representation from which the model will predict one candidate occurrence. Their input embeddings are shared across examples, but their contextualized states depend on the video and query.

\parahead{Joint multimodal contextualization.}
We concatenate the pooled video features, language tokens, and moment slots and process them within the pretrained VLM backbone $\mathcal{F}_{\theta}$:
\begin{equation}
    \bm{Z}=\mathcal{F}_{\theta}\!\left(
        [\operatorname{flatten}(\bm{P});\bm{Q};\bm{U}^{m}]
    \right).
    \label{eq:joint_encoding}
\end{equation}
The backbone's full-attention layers permit bidirectional interactions among these token groups, while its linear-attention layers retain their pretrained causal computation. Thus, candidate moments are contextualized within the VLM rather than predicted only from its extracted features. We extract the resulting slot states $\bm{H}=\{\bm{h}_k\}_{k=1}^{K}\in\mathbb{R}^{K\times D}$ and video states $\bm{F}^{(R)}\in\mathbb{R}^{T\times R\times D}$. Averaging the $R$ spatial states at each temporal position gives frame representations
\begin{equation}
    \bm{f}_t=\frac{1}{R}\sum_{r=1}^{R}\bm{F}^{(R)}_{t,r},
    \qquad \bm{F}\in\mathbb{R}^{T\times D}.
    \label{eq:frame_states}
\end{equation}
The slot and frame states provide complementary representations: the former encode query-conditioned candidate moments, while the latter provide the temporal evidence used to localize them.

\subsection{Structured Temporal Localization}
\label{sec:temporal_prediction}

Each moment slot predicts \emph{where} an event occurs and \emph{how strongly} the predicted interval is supported. We compare slot state $\bm{h}_k$ with frame state $\bm{f}_t$ using three independent heads for start, end, and membership prediction. Each head projects and $\ell_2$-normalizes the two states, then computes a scaled dot product:
\begin{equation}
    z_k^{a}(t)=\gamma_a\left\langle
    \operatorname{norm}(W_h^a\bm{h}_k),
    \operatorname{norm}(W_f^a\bm{f}_t)
    \right\rangle
    \label{eq:temporal_head}
\end{equation}
where $a\in\{\mathrm{start},\mathrm{end},\mathrm{mem}\}$ Here $\gamma_a$ is a learned scale. The heads produce logits $S_k(t)$, $E_k(t)$, and $M_k(t)$, which respectively score frame $t$ as the beginning, end, or part of candidate moment $k$. Collectively, $S,E,M\in\mathbb{R}^{K\times T}$.

\parahead{Boundary prediction.}
For each slot, we choose the highest-scoring valid pair of endpoints:
\begin{equation}
    (s_k,e_k)=\underset{0\leq s\leq e<T}{\operatorname{argmax}}
       \bigl[S_k(s)+E_k(e)\bigr],\qquad I_k=[s_k,e_k].
    \label{eq:boundary_decoding}
\end{equation}
This directly predicts an interval, with the constraint that its start cannot follow its end.

\parahead{Membership-based confidence.}
The membership head supplies frame-level evidence for the candidate interval. We average its \emph{raw logits} inside the predicted span and map the result to a confidence score:
\begin{equation}
    \bar m_k=\frac{1}{e_k-s_k+1}\sum_{t=s_k}^{e_k}M_k(t),
    \qquad p_k=\sigma(\alpha\bar m_k+c),
    \label{eq:membership_confidence}
\end{equation}
where $\alpha$ and $c$ are learned scalars shared across slots. The boundaries determine the interval, while membership evidence determines its score; membership does not directly modify the decoded endpoints. The resulting candidate set is $\widehat{\mathcal{C}}=\{(I_k,p_k)\}_{k=1}^{K}$.

\subsection{Localization-Aware Training}
\label{sec:training}

We supervise each slot to predict accurate boundaries, identify frames belonging to the event, and assign higher confidence to better-localized intervals. Training must also accommodate multiple occurrences of different durations and datasets with different annotation completeness.

\parahead{Multi-scale anchor-guided assignment.}
Let $\mathcal{Y}=\{G_j=[a_j,b_j]\}_{j=1}^{J}$ denote the annotated moments mapped to the temporal grid. Each slot $k$ is associated with a fixed anchor $A_k^{\mathrm f}$ from a multi-scale temporal pyramid spanning different locations and durations. Anchors guide target assignment; they are not additional coordinate inputs to the backbone in Eq.~\ref{eq:joint_encoding}. Each anchor is matched to its highest-IoU ground-truth interval. Slots with anchor IoU at least $0.5$ are positive, those in $[0.4,0.5)$ are ignored, and the rest are negative. We additionally use Hungarian matching to assign a distinct positive slot to each ground-truth moment when $J\leq K$, retaining the other threshold-based positives. Several slots may therefore be supervised by the same occurrence. Let $\mathcal{P}$ and $\mathcal{N}$ be the positive and negative slot sets, and $\mu(k)$ the ground-truth index assigned to positive slot $k$ (Appendix~\ref{app:assignment_details}).

\parahead{Boundary and membership supervision.}
For each positive slot $k$, the start and end heads receive one-hot targets at $a_{\mu(k)}$ and $b_{\mu(k)}$. The boundary loss $\mathcal{L}_{\mathrm{boundary}}$ sums binary cross-entropy (BCE) over all valid temporal positions for both heads. The membership loss $\mathcal{L}_{\mathrm{membership}}$ applies BCE to $M_k(t)$ with target $\mathbf{1}[a_{\mu(k)}\leq t\leq b_{\mu(k)}]$. Thus, boundary supervision identifies an event's endpoints, while membership supervision covers its entire temporal extent. Both losses are averaged over valid positions and positive assignments within a sample and then across samples with positive assignments (Appendix~\ref{app:loss_details}).

\parahead{IoU-aware presence supervision.}
Binary presence supervision treats a partially overlapping interval and a precisely localized interval as equally positive. Instead, we train the confidence $p_k$ to reflect the quality of the predicted interval. For positive slots we use a target that increases with the interval's temporal IoU; negative slots receive zero:
\begin{equation}
    \scalebox{0.9}{$\displaystyle
    q_k=\begin{cases}
      q_0+(1-q_0)\operatorname{sg}\!\left[
      \operatorname{IoU}(I_k,G_{\mu(k)})\right],
      & k\in\mathcal{P},\\
      0, & k\in\mathcal{N}.
    \end{cases}
    $}
    \label{eq:quality_target}
\end{equation}
Here $q_0=0.25$, and $\operatorname{sg}$ stops gradients through the target. The floor $q_0$ retains a positive target for assigned slots even when their current predictions have low overlap. We train $p_k$ with quality focal loss (QFL), which weights BCE by $|p_k-q_k|^2$ to emphasize inaccurate confidence predictions. Because the decoded boundaries are discrete and the IoU target is detached, this loss supervises confidence rather than backpropagating through boundary selection.

We distinguish datasets with complete and incomplete moment annotations. For fully annotated examples, both positive and negative slots contribute to the presence loss. When only positive occurrences are annotated, we supervise the matched positive slots but do not treat unmatched slots as negatives, since they may correspond to unannotated events. Ignored slots are excluded in either case. The presence loss is normalized by the number of positive slots (Appendix~\ref{app:loss_details}).

\parahead{Joint objective.}
The final loss is
\begin{equation}
    \scalebox{0.9}{$\displaystyle
    \mathcal{L}=\lambda_{\mathrm{bnd}}\mathcal{L}_{\mathrm{boundary}}
      +\lambda_{\mathrm{mem}}\mathcal{L}_{\mathrm{membership}}
      +\lambda_{\mathrm{pres}}\mathcal{L}_{\mathrm{presence}},
    $}
    \label{eq:total_loss}
\end{equation}
with all three weights set to $1$. We jointly train the VLM backbone, moment slots, spatial pooler, prediction heads, and shared confidence-calibration parameters; the visual encoder remains frozen.

\subsection{High-Resolution Video Encoding}
\label{sec:spatial_pooling}

Precise temporal localization can depend on subtle spatial changes, yet retaining all spatial tokens through the VLM backbone is computationally expensive. We therefore study \emph{when} to compress spatial information while keeping the moment-prediction and training objectives unchanged.

The standard \OURS{} model pools each frame's $L$ visual tokens to $R$ before joint encoding, so the backbone processes $TR$ video tokens. In contrast, \textbf{\OURS{}-High} delays pooling until \emph{after} joint encoding:
\begin{equation}
    \bm{Z}^{\mathrm{High}}=\mathcal{F}_{\theta}\!\left(
       [\operatorname{flatten}(\bm{X});\bm{Q};\bm{U}^{m}]
    \right).
    \label{eq:high_joint_encoding}
\end{equation}
The backbone now processes all $TL$ spatial video tokens alongside the language query and moment slots. We pool its contextualized video states from $L$ to $R$ per temporal position and average them to obtain frame states $\bm{F}\in\mathbb{R}^{T\times D}$. Slot states and the three temporal heads are defined as before. The two variants thus differ in whether the spatial evidence is compressed \emph{before} or \emph{after} multimodal contextualization. \OURS{}-High preserves more spatial detail for interactions with the query and candidate moments, at the cost of a longer backbone sequence but without increasing the backbone parameter count. Both variants use the same temporal grid; this change increases spatial fidelity, not temporal sampling resolution.

\subsection{Inference}
\label{sec:inference}

A single forward pass produces $K$ scored intervals. Because several slots can predict the same occurrence, we first use linear score-weighted consensus to rank candidates: each candidate receives support proportional to its overlap with other candidates whose raw confidence is at least $0.05$, weighted by those candidates' scores. Consensus is computed on the full candidate set before suppression (Appendix~\ref{app:decoding_details}).

For multi-moment grounding, we retain candidates with raw confidence $p_k\geq0.2$, apply greedy temporal non-maximum suppression (NMS) in descending consensus-score order, and suppress an interval when its IoU with a previously retained interval exceeds $0.5$. We return at most ten moments. For single-moment grounding, we return the highest-ranked candidate without a confidence threshold. Finally, each inclusive span $[s_k,e_k]$ is mapped back to seconds using the video duration and temporal grid, yielding the predicted interval set $\widehat{\mathcal{Y}}$ (Appendix~\ref{app:decoding_details}).

\section{Experiments}
\label{sec:experiments}

We evaluate \OURS{} to answer three questions. First, how effectively can pretrained VLMs be adapted into structured temporal grounders? Second, how does performance scale with model capacity, and can smaller models with higher resolution match performance? Third, how do the proposed training objectives, particularly IoU-aware confidence supervision and multi-scale assignment, contribute to localization accuracy? We investigate these questions through comparisons with 27 baselines across nine benchmarks, controlled training ablations, computational efficiency analyses, and qualitative examples.

\subsection{Setup}
\label{sec:experimental_setup}

\parahead{Implementation details.}
We train on 282,967 video--query annotations from eight datasets: TimeLens-100K~\citep{Zhang2025TimeLensRV}, OMTG-56K~\citep{Xu2026TowardsOT}, LongVALE~\citep{geng2025longvale}, COIN~\citep{tang2019coin}, ActivityNet-Captions~\citep{krishna2017dense}, QVHighlights~\citep{Lei2021QVHighlightsDM}, ProcObject-10K~\citep{guo2025procobject}, and Soccer-GMR~\citep{Ding2026RetrievingAR}. We evaluate on nine benchmarks: ActivityNet~\citep{krishna2017dense}, QVHighlights~\citep{Lei2021QVHighlightsDM}, LongVALE~\citep{geng2025longvale}, COIN~\citep{tang2019coin}, ProcObject~\citep{guo2025procobject}, OMTG-Bench~\citep{Xu2026TowardsOT}, Soccer-GMR~\citep{Ding2026RetrievingAR}, ST-Evidence-Gen~\citep{wang2026evidence}, and EG-VQA. ProcObject\textsuperscript{multi} and ProcObject\textsuperscript{single} denote its multi-moment and single-moment test subsets, respectively.
Unless otherwise specified, we use $R=16$ spatial queries, $K=32$ Slot Tokens, loss weights $\lambda_{\mathrm{bnd}}{:}\lambda_{\mathrm{mem}}{:}\lambda_{\mathrm{pres}}=1{:}1{:}1$, and linear score-weighted consensus before NMS (Appendix~\ref{app:decoding_details}). Appendix~\ref{app:data_composition} describes the datasets and preprocessing.

\parahead{Baselines.} Table~\ref{tab:main_results} includes five non-LLM and 22 LLM-based baselines. The non-LLM group includes Moment-DETR~\citep{Lei2021QVHighlightsDM}, CG-DETR~\citep{Moon2023CorrelationguidedQC}, EaTR~\citep{Jang2023KnowingWT}, FlashVTG~\citep{Cao2024FlashVTGFL}, and GMR~\citep{Ding2026RetrievingAR}. The LLM-based group comprises 21 released models and a same-data Qwen3.5-0.8B SFT baseline~\citep{qwen2026qwen35} (Appendix~\ref{app:training_config}).

\subsection{Main Results}
\label{sec:main_experiments}

Table~\ref{tab:main_results} compares \OURS{} and \OURS{}-High with 27 baselines on the test sets under the setup in Sec.~\ref{sec:experimental_setup}. \OURS{}-High 0.8B is trained for three epochs on the same mixture. Sec.~\ref{sec:architecture} describes the two pooling placements.

\begin{table*}[t]
\centering
\caption{\textbf{Main Results.} Grounding performance on nine benchmarks (mIoU and R1@0.5, \%). Avg. is the mean over ten evaluation settings. $\Delta$ vs.\ Base denotes gains over the corresponding Qwen3.5 base. Bold, underlined values mark column bests, including ties.}
\label{tab:main_results}
\label{tab:main_results_llm}
\label{tab:main_results_nonllm}
\begingroup
\sffamily\fontsize{6.5}{9.5}\selectfont
\setlength{\tabcolsep}{1.2pt}\renewcommand{\arraystretch}{1.18}
\newcommand{\mldataset}[1]{\multicolumn{2}{c}{\parbox[c][17pt][c]{38pt}{\centering\fontsize{6.5}{7.5}\selectfont #1}}}
\resizebox{1.0\textwidth}{!}{%
\begin{tabular}{@{}>{\fontsize{6.5}{8}\selectfont\centering\arraybackslash}m{14pt}>{\fontsize{6}{8}\selectfont\raggedright\arraybackslash}m{60pt}*{20}{c}!{{\color{mlBlue}\vrule width 0.45pt}}*{2}{c}@{}}
\mltoprule
 & & \multicolumn{10}{c}{\textbf{Multi-moment}} & \multicolumn{10}{c}{\textbf{Single-moment}} & \multicolumn{2}{c}{} \\
\cmidrule(lr){3-12}\cmidrule(lr){13-22}
 & & \mldataset{OMTG} & \mldataset{Soccer-GMR} & \mldataset{ST-Evidence} & \mldataset{\resizebox{38pt}{!}{ProcObject\textsuperscript{multi}}} & \mldataset{EG-VQA} & \mldataset{ActivityNet} & \mldataset{QVHighlights} & \mldataset{LongVALE} & \mldataset{COIN} & \mldataset{\resizebox{38pt}{!}{ProcObject\textsuperscript{single}}} & \multicolumn{2}{!{{\color{mlBlue}\vrule width 0.45pt}}c@{}}{\cellcolor{mlBlue!12}\parbox[c][17pt][c]{38pt}{\centering\fontsize{6.5}{7.5}\selectfont\textcolor{black}{\textbf{Avg.}}}} \\
\cmidrule(lr){3-4}\cmidrule(lr){5-6}\cmidrule(lr){7-8}\cmidrule(lr){9-10}\cmidrule(lr){11-12}\cmidrule(lr){13-14}\cmidrule(lr){15-16}\cmidrule(lr){17-18}\cmidrule(lr){19-20}\cmidrule(lr){21-22}\cmidrule(lr){23-24}
\textcolor{mlInk}{\textbf{Size}} & \textcolor{mlInk}{\textbf{Model}} & {\fontsize{5.5}{7}\selectfont mIoU} & {\fontsize{5.3}{7}\selectfont\mbox{R1@0.5}} & {\fontsize{5.5}{7}\selectfont mIoU} & {\fontsize{5.3}{7}\selectfont\mbox{R1@0.5}} & {\fontsize{5.5}{7}\selectfont mIoU} & {\fontsize{5.3}{7}\selectfont\mbox{R1@0.5}} & {\fontsize{5.5}{7}\selectfont mIoU} & {\fontsize{5.3}{7}\selectfont\mbox{R1@0.5}} & {\fontsize{5.5}{7}\selectfont mIoU} & {\fontsize{5.3}{7}\selectfont\mbox{R1@0.5}} & {\fontsize{5.5}{7}\selectfont mIoU} & {\fontsize{5.3}{7}\selectfont\mbox{R1@0.5}} & {\fontsize{5.5}{7}\selectfont mIoU} & {\fontsize{5.3}{7}\selectfont\mbox{R1@0.5}} & {\fontsize{5.5}{7}\selectfont mIoU} & {\fontsize{5.3}{7}\selectfont\mbox{R1@0.5}} & {\fontsize{5.5}{7}\selectfont mIoU} & {\fontsize{5.3}{7}\selectfont\mbox{R1@0.5}} & {\fontsize{5.5}{7}\selectfont mIoU} & {\fontsize{5.3}{7}\selectfont\mbox{R1@0.5}} & \cellcolor{mlBlue!12}{\fontsize{5.5}{7}\selectfont mIoU} & \cellcolor{mlBlue!12}{\fontsize{5.3}{7}\selectfont\mbox{R1@0.5}} \\
\midrule[0.4pt]
\rowcolor{mlBlue!6}\multicolumn{24}{@{}l@{}}{\textcolor{mlInk}{\textbf{Detection Base}}} \\
\addlinespace[1pt]
-- & \textcolor{mlMuted}{Moment-DETR}~\citep{Lei2021QVHighlightsDM} & 46.9 & 44.4 & 25.5 & 15.8 & 40.8 & 29.9 & 60.3 & 65.7 & 41.9 & 37.3 & 27.0 & 24.2 & 47.0 & 47.9 & 22.4 & 20.9 & 29.0 & 29.4 & 37.5 & 38.2 & \cellcolor{mlBlue!4}37.8 & \cellcolor{mlBlue!4}35.4 \\
-- & \textcolor{mlMuted}{CG-DETR}~\citep{Moon2023CorrelationguidedQC} & 46.0 & 45.0 & 26.4 & 16.7 & 38.1 & 28.1 & 59.9 & 64.0 & 42.1 & 37.4 & 28.1 & 25.2 & 48.2 & 49.3 & 24.4 & 23.3 & 31.2 & 32.2 & 38.5 & 36.0 & \cellcolor{mlBlue!4}38.3 & \cellcolor{mlBlue!4}35.7 \\
-- & \textcolor{mlMuted}{EaTR}~\citep{Jang2023KnowingWT} & 48.7 & 47.8 & 27.2 & 17.7 & 39.2 & 27.4 & 60.3 & 65.2 & 42.9 & 40.0 & 29.2 & 26.5 & 47.5 & 49.5 & 24.0 & 23.1 & 30.5 & 30.9 & 38.5 & 37.0 & \cellcolor{mlBlue!4}38.8 & \cellcolor{mlBlue!4}36.5 \\
-- & \textcolor{mlMuted}{FlashVTG}~\citep{Cao2024FlashVTGFL} & 46.4 & 41.6 & 19.7 & 2.4 & 41.6 & 32.9 & 60.3 & 64.5 & 43.3 & 40.9 & 26.0 & 22.5 & 46.8 & 48.2 & 21.1 & 20.0 & 25.5 & 23.1 & 37.8 & 38.7 & \cellcolor{mlBlue!4}36.9 & \cellcolor{mlBlue!4}33.5 \\
-- & \textcolor{mlMuted}{GMR}~\citep{Ding2026RetrievingAR} & 46.4 & 42.8 & 15.4 & 3.9 & 42.6 & 30.5 & 60.3 & 65.4 & 44.6 & 41.1 & 26.4 & 24.4 & 44.6 & 46.7 & 19.5 & 19.7 & 24.8 & 24.7 & 36.6 & 35.5 & \cellcolor{mlBlue!4}36.1 & \cellcolor{mlBlue!4}33.5 \\
\addlinespace[2pt]
\midrule[0.4pt]
\rowcolor{mlBlue!6}\multicolumn{24}{@{}l@{}}{\textcolor{mlInk}{\textbf{LLM Base}}} \\
\addlinespace[1pt]
\cellcolor{white}-- & \textcolor{mlMuted}{GPT-6.1-Terra}~\citep{openai2026gpt61terra} & 62.5 & 62.5 & 18.3 & 3.6 & 40.0 & 35.3 & 33.0 & 18.9 & 34.3 & 31.3 & 64.0 & 73.5 & 67.9 & 71.6 & 52.3 & 59.0 & 37.5 & 38.9 & 30.4 & 31.1 & \cellcolor{mlBlue!4}44.0 & \cellcolor{mlBlue!4}42.6 \\
\cellcolor{white}-- & \textcolor{mlMuted}{Gemini-3.8-Flash}~\citep{google2026gemini38flash} & 54.0 & 56.2 & 20.7 & 5.5 & 41.2 & 29.4 & 32.9 & 21.6 & 27.2 & 22.9 & 60.8 & 68.8 & 65.8 & 69.0 & 56.3 & 62.9 & 35.6 & 36.3 & 29.6 & 26.7 & \cellcolor{mlBlue!4}42.4 & \cellcolor{mlBlue!4}39.9 \\
\cellcolor{white} & \textcolor{mlMuted}{Qwen3-VL-30B-A3B}~\citep{Bai2025Qwen3VLTR} & 56.7 & 62.2 & 10.4 & 3.5 & 33.9 & 26.8 & 30.1 & 25.7 & 32.1 & 29.9 & 49.7 & 54.1 & 60.3 & 66.7 & 33.9 & 34.8 & 35.0 & 36.0 & 32.3 & 28.5 & \cellcolor{mlBlue!4}37.4 & \cellcolor{mlBlue!4}36.8 \\
\cellcolor{white} & \textcolor{mlMuted}{Qwen3.5-27B}~\citep{qwen2026qwen35} & \mlbest{64.3} & \mlbest{73.8} & 14.0 & 5.3 & 43.1 & 42.1 & 36.6 & 30.2 & 33.8 & 31.1 & 54.3 & 58.2 & 65.2 & 70.9 & 42.2 & 42.2 & 38.6 & 39.8 & 33.0 & 29.0 & \cellcolor{mlBlue!4}42.5 & \cellcolor{mlBlue!4}42.3 \\
\cellcolor{white} & \textcolor{mlMuted}{Qwen3.6-27B}~\citep{qwen3.6-27b} & 60.4 & 67.8 & 14.8 & 6.8 & 42.6 & 39.0 & 44.7 & 42.7 & 39.9 & 38.0 & 52.9 & 56.5 & 63.3 & 68.3 & 43.6 & 44.5 & 37.8 & 39.1 & 35.1 & 32.8 & \cellcolor{mlBlue!4}43.5 & \cellcolor{mlBlue!4}43.5 \\
\cellcolor{white} & \textcolor{mlMuted}{Qwen3.8-27B}~\citep{qwen38} & 63.1 & 71.6 & 13.1 & 6.3 & \mlbest{45.9} & \mlbest{43.3} & 33.8 & 30.6 & 38.5 & 36.5 & 51.7 & 55.2 & 63.9 & 70.2 & 41.8 & 43.6 & 35.6 & 36.2 & 33.2 & 31.0 & \cellcolor{mlBlue!4}42.1 & \cellcolor{mlBlue!4}42.4 \\
\cellcolor{white} & \textcolor{mlMuted}{Molmo2-8B}~\citep{clark2026molmo2openweightsdata} & 54.0 & 59.4 & 7.3 & 1.8 & 33.8 & 28.7 & 32.6 & 28.7 & 30.1 & 27.2 & 46.2 & 49.3 & 61.3 & 67.8 & 34.0 & 32.2 & 30.1 & 30.4 & 32.1 & 28.5 & \cellcolor{mlBlue!4}36.2 & \cellcolor{mlBlue!4}35.4 \\
\cellcolor{white} & \textcolor{mlMuted}{InternVL3.5-8B}~\citep{wang2025internvl3_5} & 31.6 & 25.0 & 4.0 & 0.2 & 25.7 & 14.6 & 15.9 & 9.1 & 24.8 & 19.9 & 29.4 & 27.4 & 40.3 & 41.1 & 20.2 & 16.6 & 18.6 & 15.2 & 13.7 & 7.4 & \cellcolor{mlBlue!4}22.4 & \cellcolor{mlBlue!4}17.6 \\
\cellcolor{white} & \textcolor{mlMuted}{TimeLens2-8B}~\citep{Zhu2026TimeLens2GV} & 54.0 & 55.6 & 10.8 & 4.4 & 43.4 & 37.2 & 35.5 & 28.2 & 38.8 & 36.2 & \mlbest{56.1} & \mlbest{59.9} & \mlbest{68.9} & \mlbest{75.0} & 44.6 & 45.9 & 35.2 & 35.2 & 34.4 & 31.3 & \cellcolor{mlBlue!4}42.2 & \cellcolor{mlBlue!4}40.9 \\
\cellcolor{white} & \textcolor{mlMuted}{Qwen3.5-9B}~\citep{qwen2026qwen35} & 48.4 & 55.6 & 11.5 & 5.0 & 34.8 & 31.1 & 17.8 & 13.2 & 24.5 & 22.2 & 50.0 & 54.1 & 63.2 & 69.4 & 43.9 & 45.6 & 35.1 & 36.5 & 26.7 & 22.3 & \cellcolor{mlBlue!4}35.6 & \cellcolor{mlBlue!4}35.5 \\
\cellcolor{white}\multirow{-9}{*}{\rotatebox[origin=c]{90}{\textcolor{mlMuted}{$\geq7$B}}} & \textcolor{mlMuted}{MiMo-V2.6-9B}~\citep{mimo2026v26} & 57.2 & 62.5 & 6.5 & 2.0 & 32.3 & 29.9 & 26.0 & 25.5 & 29.2 & 29.9 & 45.2 & 47.2 & 61.2 & 66.5 & 32.4 & 31.2 & 28.5 & 27.1 & 23.8 & 20.8 & \cellcolor{mlBlue!4}34.2 & \cellcolor{mlBlue!4}34.3 \\
\addlinespace[2pt]
\cmidrule{1-24}
\addlinespace[1pt]
\cellcolor{white} & \textcolor{mlMuted}{InternVL3.5-4B}~\citep{wang2025internvl3_5} & 27.6 & 20.3 & 2.5 & 0.4 & 23.9 & 19.5 & 13.5 & 10.3 & 25.7 & 21.7 & 29.0 & 26.0 & 40.4 & 41.1 & 18.6 & 15.0 & 15.7 & 11.7 & 14.1 & 8.7 & \cellcolor{mlBlue!4}21.1 & \cellcolor{mlBlue!4}17.5 \\
\cellcolor{white} & \textcolor{mlMuted}{Qwen3-VL-4B}~\citep{Bai2025Qwen3VLTR} & 39.7 & 40.0 & 6.3 & 1.3 & 37.2 & 29.3 & 31.0 & 30.2 & 29.7 & 29.1 & 44.2 & 46.4 & 56.6 & 61.3 & 32.8 & 33.1 & 29.6 & 29.0 & 31.9 & 28.8 & \cellcolor{mlBlue!4}33.9 & \cellcolor{mlBlue!4}32.8 \\
\cellcolor{white} & \textcolor{mlMuted}{Molmo2-4B}~\citep{clark2026molmo2openweightsdata} & 54.3 & 58.4 & 7.5 & 0.9 & 34.3 & 32.3 & 26.6 & 21.8 & 27.9 & 25.6 & 44.3 & 47.2 & 60.2 & 66.8 & 35.3 & 34.3 & 26.9 & 27.3 & 24.2 & 18.1 & \cellcolor{mlBlue!4}34.2 & \cellcolor{mlBlue!4}33.3 \\
\cellcolor{white} & \textcolor{mlMuted}{TimeLens2-4B}~\citep{Zhu2026TimeLens2GV} & 55.7 & 58.1 & 9.2 & 2.4 & 43.6 & 42.1 & 35.9 & 31.1 & 38.6 & 35.9 & 55.2 & 58.6 & 68.7 & 74.5 & 43.8 & 44.5 & 34.9 & 34.4 & 31.7 & 27.3 & \cellcolor{mlBlue!4}41.7 & \cellcolor{mlBlue!4}40.9 \\
\noalign{\vskip-\aboverulesep\vskip-0.35pt}\arrayrulecolor{gray}\cmidrule[0.35pt]{2-24}\arrayrulecolor{mlRule}\noalign{\vskip-\belowrulesep}
\cellcolor{white} & \textcolor{mlMuted}{\textbf{Qwen3.5-4B}}~\citep{qwen2026qwen35} {\fontsize{5.5}{7}\selectfont\textcolor{black}{\textbf{Base}}} & 58.9 & 66.9 & 10.1 & 3.3 & 40.9 & 39.0 & 25.7 & 19.9 & 27.9 & 26.1 & 49.9 & 52.9 & 63.5 & 68.9 & 39.7 & 40.1 & 35.5 & 35.6 & 29.3 & 25.6 & 38.1 & 37.8 \\
\rowcolor{mlOursBg}
\cellcolor{white} & \textcolor{mlTeal}{\textbf{\OURS{} 4B}} & 52.6 & 54.7 & \mlbest{31.5} & \mlbest{26.8} & 40.8 & 34.8 & \mlbest{60.8} & \mlbest{65.9} & 38.7 & 33.2 & 44.8 & 46.1 & 62.2 & 66.6 & \mlbest{54.0} & \mlbest{58.4} & \mlbest{43.7} & \mlbest{47.2} & \mlbest{48.3} & \mlbest{48.4} & 47.8 & \mlbest{48.2} \\
\rowcolor{mlOursBg}
\cellcolor{white}\multirow{-7}{*}{\rotatebox[origin=c]{90}{\textcolor{mlMuted}{$4$B}}} & \textcolor{mlTeal}{\textbf{$\Delta$ vs.\ Base}} & \textcolor{mlTeal}{-6.3} & \textcolor{mlTeal}{-12.2} & \textcolor{mlTeal}{+21.4} & \textcolor{mlTeal}{+23.5} & \textcolor{mlTeal}{-0.1} & \textcolor{mlTeal}{-4.3} & \textcolor{mlTeal}{+35.1} & \textcolor{mlTeal}{+46.1} & \textcolor{mlTeal}{+10.8} & \textcolor{mlTeal}{+7.1} & \textcolor{mlTeal}{-5.1} & \textcolor{mlTeal}{-6.8} & \textcolor{mlTeal}{-1.3} & \textcolor{mlTeal}{-2.3} & \textcolor{mlTeal}{+14.3} & \textcolor{mlTeal}{+18.3} & \textcolor{mlTeal}{+8.2} & \textcolor{mlTeal}{+11.5} & \textcolor{mlTeal}{+19.0} & \textcolor{mlTeal}{+22.8} & \textcolor{mlTeal}{+9.6} & \textcolor{mlTeal}{+10.4} \\
\addlinespace[2pt]
\cmidrule{1-24}
\addlinespace[1pt]
\cellcolor{white} & \textcolor{mlMuted}{Marlin-2B}~\citep{nemostation2026marlin} & 20.1 & 10.6 & 8.5 & 6.6 & 34.3 & 25.0 & 15.3 & 8.1 & 18.0 & 12.7 & 34.6 & 35.6 & 44.7 & 46.5 & 20.3 & 18.7 & 21.0 & 19.5 & 16.5 & 10.4 & \cellcolor{mlBlue!4}23.3 & \cellcolor{mlBlue!4}19.4 \\
\cellcolor{white} & \textcolor{mlMuted}{Qwen3-VL-2B}~\citep{Bai2025Qwen3VLTR} & 31.9 & 30.3 & 4.6 & 0.9 & 37.4 & 29.9 & 25.3 & 23.5 & 24.1 & 20.9 & 39.2 & 39.1 & 54.1 & 57.4 & 30.1 & 27.6 & 25.9 & 24.0 & 26.8 & 24.3 & \cellcolor{mlBlue!4}29.9 & \cellcolor{mlBlue!4}27.8 \\
\cellcolor{white} & \textcolor{mlMuted}{TimeLens2-2B}~\citep{Zhu2026TimeLens2GV} & 38.7 & 38.1 & 8.0 & 2.2 & 41.4 & 34.8 & 37.8 & 32.6 & 35.1 & 31.6 & 47.7 & 50.2 & 65.6 & 71.3 & 37.9 & 37.2 & 27.9 & 24.9 & 32.9 & 29.3 & \cellcolor{mlBlue!4}37.3 & \cellcolor{mlBlue!4}35.2 \\
\noalign{\vskip-\aboverulesep\vskip-0.35pt}\arrayrulecolor{gray}\cmidrule[0.35pt]{2-24}\arrayrulecolor{mlRule}\noalign{\vskip-\belowrulesep}
\cellcolor{white} & \textcolor{mlMuted}{\textbf{Qwen3.5-2B}}~\citep{qwen2026qwen35} {\fontsize{5.5}{7}\selectfont\textcolor{black}{\textbf{Base}}} & 38.2 & 39.7 & 6.4 & 2.2 & 38.1 & 34.2 & 31.2 & 28.7 & 25.4 & 23.1 & 36.9 & 38.6 & 48.9 & 51.9 & 28.5 & 26.7 & 28.4 & 26.6 & 30.6 & 27.1 & 31.3 & 29.9 \\
\rowcolor{mlOursBg}
\cellcolor{white} & \textcolor{mlTeal}{\textbf{\OURS{} 2B}} & 51.4 & 50.9 & 27.7 & 21.3 & 40.9 & 33.5 & 59.8 & 65.0 & 41.4 & 36.2 & 41.2 & 41.4 & 60.9 & 64.8 & 47.6 & 50.5 & 41.2 & 44.5 & 46.8 & 46.4 & 45.9 & 45.5 \\
\rowcolor{mlOursBg}
\cellcolor{white}\multirow{-6}{*}{\rotatebox[origin=c]{90}{\textcolor{mlMuted}{$2$B}}} & \textcolor{mlTeal}{\textbf{$\Delta$ vs.\ Base}} & \textcolor{mlTeal}{+13.3} & \textcolor{mlTeal}{+11.3} & \textcolor{mlTeal}{+21.3} & \textcolor{mlTeal}{+19.1} & \textcolor{mlTeal}{+2.8} & \textcolor{mlTeal}{-0.6} & \textcolor{mlTeal}{+28.5} & \textcolor{mlTeal}{+36.3} & \textcolor{mlTeal}{+16.0} & \textcolor{mlTeal}{+13.1} & \textcolor{mlTeal}{+4.2} & \textcolor{mlTeal}{+2.8} & \textcolor{mlTeal}{+12.0} & \textcolor{mlTeal}{+13.0} & \textcolor{mlTeal}{+19.1} & \textcolor{mlTeal}{+23.8} & \textcolor{mlTeal}{+12.9} & \textcolor{mlTeal}{+17.9} & \textcolor{mlTeal}{+16.2} & \textcolor{mlTeal}{+19.4} & \textcolor{mlTeal}{+14.6} & \textcolor{mlTeal}{+15.6} \\
\addlinespace[2pt]
\cmidrule{1-24}
\addlinespace[1pt]
\cellcolor{white} & \textcolor{mlMuted}{Qwen3.5-0.8B SFT} & 50.2 & 53.1 & 10.1 & 9.4 & 36.8 & 28.7 & 46.7 & 52.5 & 31.6 & 29.9 & 44.7 & 46.6 & 63.4 & 67.9 & 36.6 & 37.3 & 27.6 & 26.5 & 40.5 & 38.2 & \cellcolor{mlBlue!4}38.8 & \cellcolor{mlBlue!4}39.0 \\
\noalign{\vskip-\aboverulesep\vskip-0.35pt}\arrayrulecolor{gray}\cmidrule[0.35pt]{2-24}\arrayrulecolor{mlRule}\noalign{\vskip-\belowrulesep}
\cellcolor{white} & \textcolor{mlMuted}{\textbf{Qwen3.5-0.8B}}~\citep{qwen2026qwen35} {\fontsize{5.5}{7}\selectfont\textcolor{black}{\textbf{Base}}} & 17.8 & 16.6 & 2.1 & 0.7 & 20.7 & 12.2 & 11.7 & 13.0 & 13.4 & 13.1 & 26.1 & 24.4 & 42.2 & 44.1 & 13.1 & 11.4 & 19.6 & 17.8 & 25.9 & 22.6 & 19.3 & 17.6 \\

\arrayrulecolor{white}\specialrule{1pt}{0pt}{0pt}\arrayrulecolor{mlRule}
\rowcolor{mlOursBg}
\cellcolor{white} & \textcolor{mlTeal}{\textbf{\OURS{} 0.8B}} & 51.2 & 51.3 & 22.7 & 15.8 & 41.6 & 33.5 & 60.0 & 64.5 & 43.3 & 38.7 & 39.3 & 38.9 & 60.5 & 63.0 & 44.0 & 46.2 & 37.8 & 40.1 & 43.8 & 43.4 & 44.4 & 43.5 \\
\rowcolor{mlOursBg}
\cellcolor{white}\multirow{-6}{*}{\rotatebox[origin=c]{90}{\textcolor{mlMuted}{$<1$B}}} & \textcolor{mlTeal}{\textbf{$\Delta$ vs.\ Base}} & \textcolor{mlTeal}{+33.4} & \textcolor{mlTeal}{+34.7} & \textcolor{mlTeal}{+20.6} & \textcolor{mlTeal}{+15.1} & \textcolor{mlTeal}{+20.9} & \textcolor{mlTeal}{+21.3} & \textcolor{mlTeal}{+48.3} & \textcolor{mlTeal}{+51.5} & \textcolor{mlTeal}{+29.9} & \textcolor{mlTeal}{+25.6} & \textcolor{mlTeal}{+13.3} & \textcolor{mlTeal}{+14.5} & \textcolor{mlTeal}{+18.2} & \textcolor{mlTeal}{+19.0} & \textcolor{mlTeal}{+30.9} & \textcolor{mlTeal}{+34.8} & \textcolor{mlTeal}{+18.2} & \textcolor{mlTeal}{+22.3} & \textcolor{mlTeal}{+17.9} & \textcolor{mlTeal}{+20.8} & \textcolor{mlTeal}{+25.2} & \textcolor{mlTeal}{+25.9} \\

\rowcolor{mlOursBg}
\cellcolor{white} & \textcolor{mlTeal}{\textbf{\OURS{}-High 0.8B}} & 56.5 & 57.5 & 19.9 & 11.2 & 43.6 & 37.8 & 60.4 & 64.7 & \mlbest{47.5} & \mlbest{46.0} & 47.8 & 50.2 & 64.5 & 69.1 & 53.0 & 57.0 & 39.3 & 41.8 & 46.2 & 44.7 & \mlbest{47.9} & 48.0 \\
\rowcolor{mlOursBg}
\cellcolor{white} & \textcolor{mlTeal}{\textbf{$\Delta$ vs.\ Base}} & \textcolor{mlTeal}{+38.7} & \textcolor{mlTeal}{+40.9} & \textcolor{mlTeal}{+17.9} & \textcolor{mlTeal}{+10.5} & \textcolor{mlTeal}{+22.8} & \textcolor{mlTeal}{+25.6} & \textcolor{mlTeal}{+48.8} & \textcolor{mlTeal}{+51.7} & \textcolor{mlTeal}{+34.1} & \textcolor{mlTeal}{+32.9} & \textcolor{mlTeal}{+21.7} & \textcolor{mlTeal}{+25.8} & \textcolor{mlTeal}{+22.2} & \textcolor{mlTeal}{+25.0} & \textcolor{mlTeal}{+39.9} & \textcolor{mlTeal}{+45.6} & \textcolor{mlTeal}{+19.7} & \textcolor{mlTeal}{+24.0} & \textcolor{mlTeal}{+20.3} & \textcolor{mlTeal}{+22.1} & \textcolor{mlTeal}{+28.6} & \textcolor{mlTeal}{+30.4} \\

\mlbottomrule
\end{tabular}%
}
\endgroup
\end{table*}

\begin{figure*}[t]
\centering
\includegraphics[width=\textwidth]{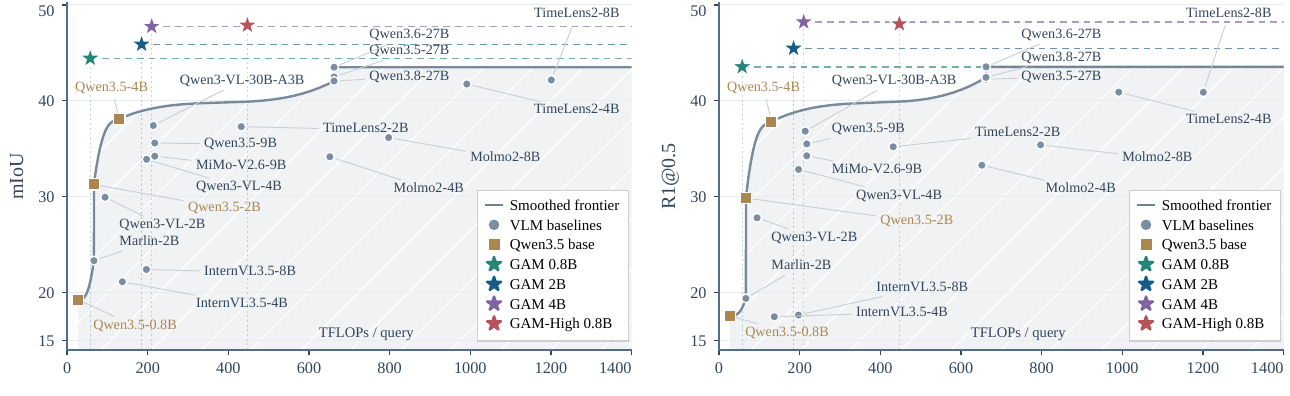}
\caption{\textbf{Computing Efficiency.} Grounding performance across nine benchmarks (mIoU, left; R1@0.5, right) versus inference cost (TFLOPs/query) for \OURS{} and VLM baselines.}
\label{fig:exp_flops}
\end{figure*}

\parahead{\OURS{} outperforms all baselines overall.} Even \OURS{} 0.8B reaches 44.4 average mIoU and 43.5 R1@0.5, compared with 43.5 and 43.5 for Qwen3.6-27B. EaTR reaches 38.8 mIoU and 36.5 R1@0.5. Against TimeLens2-8B, \OURS{} 0.8B improves average mIoU and R1@0.5 by 2.3 and 2.6 points, respectively. All four models also outperform all five detection baselines in both metrics on every single-moment setting. On OMTG, \OURS{} 0.8B leads all five detection baselines in both metrics; on ProcObject\textsuperscript{multi}, its 60.0 mIoU is close to EaTR's 60.3.

\parahead{Scaling improves grounding ability.} \OURS{} 2B reaches 45.9 average mIoU and 45.5 R1@0.5, exceeding TimeLens2-2B by 8.6 and 10.3 points, respectively. \OURS{} 4B achieves 47.8 mIoU and 48.2 R1@0.5, the highest average R1@0.5. Scaling the backbone from 0.8B to 2B to 4B improves both metrics on every single-moment setting. The 4B model leads both metrics on COIN and ProcObject\textsuperscript{single}, as well as Soccer-GMR and ProcObject\textsuperscript{multi}. On EG-VQA, the 4B model trails \OURS{} 2B by 2.7 mIoU and 3.0 R1@0.5 points.

\parahead{\OURS{}-High rivals \OURS{} 4B.} With post-backbone pooling, \OURS{}-High 0.8B achieves 47.9 average mIoU and 48.0 R1@0.5, close to the 4B model's 47.8 and 48.2. Relative to \OURS{} 0.8B, \OURS{}-High improves both metrics in nine of the ten evaluation settings, including an increase in LongVALE mIoU from 44.0 to 53.0. It also achieves the best EG-VQA results, with 47.5 mIoU and 46.0 R1@0.5. Post-backbone pooling preserves the full spatial feature sequence for joint encoding with the query and Slot Tokens, giving the backbone access to fine-grained cues for event localization. The subsequent pooling aggregates visual states that have already incorporated the query context.

\parahead{\OURS{} outperforms same-data Qwen3.5-0.8B SFT.} The Qwen3.5-0.8B SFT baseline is fine-tuned for three epochs on the same eight-dataset mixture to generate intervals autoregressively, following TimeLens2~\citep{Zhu2026TimeLens2GV}. Qwen3.5-0.8B SFT reaches 38.8 average mIoU and 39.0 R1@0.5, compared with 44.4 and 43.5 for \OURS{} 0.8B. The mIoU gains are particularly large on Soccer-GMR and COIN, at 12.5 and 10.2 points, respectively. \OURS{}-High outperforms Qwen3.5-0.8B SFT in both metrics on all ten settings.

\begin{figure*}[t]
\centering
\includegraphics[width=0.9\textwidth]{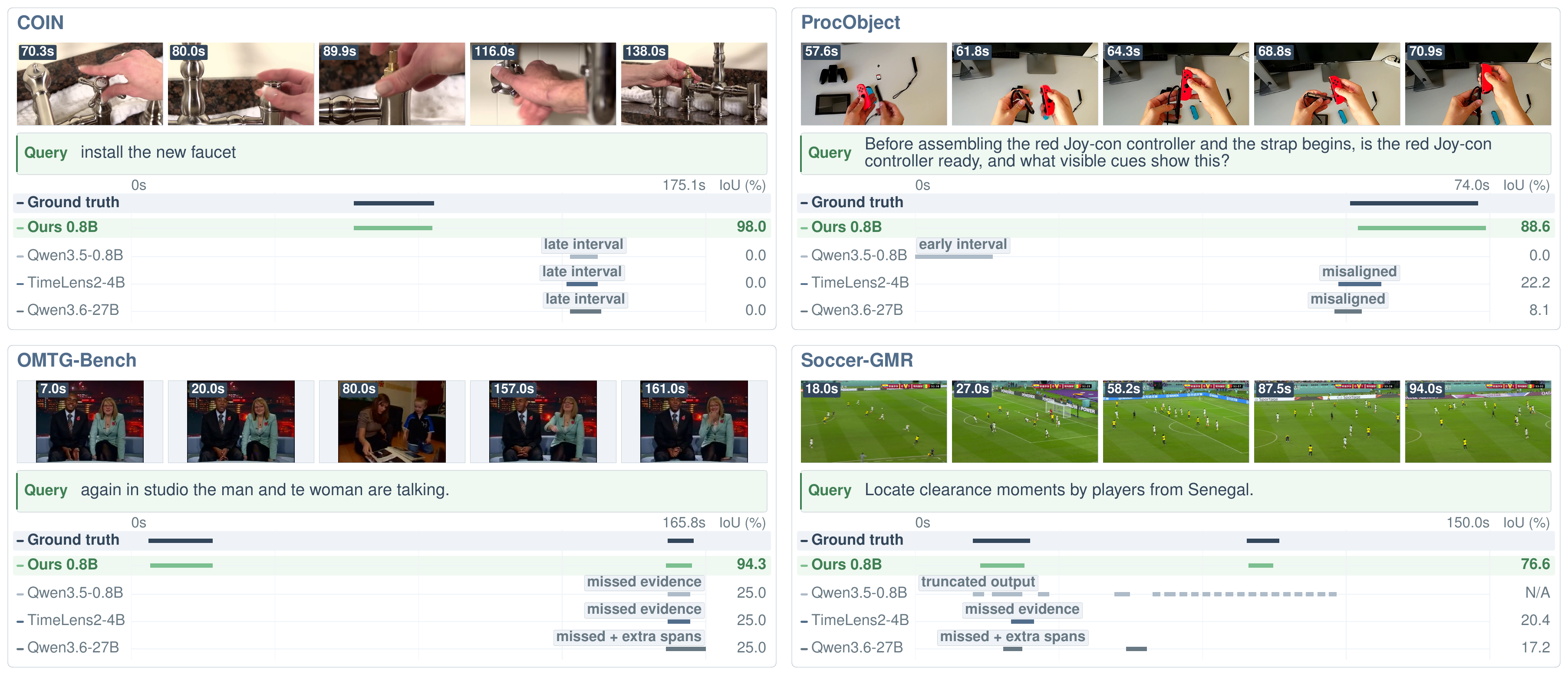}
\caption{\textbf{Case Studies.} Grounding predictions from \OURS{} 0.8B and three baselines on COIN, ProcObject, OMTG-Bench, and Soccer-GMR.}
\label{fig:exp_cases}
\end{figure*}

\subsection{Efficiency Analysis}
\label{sec:exp_efficiency}
\parahead{Parameter Efficiency.} Figure~\ref{fig:model_size_performance} shows that \textbf{\OURS{} and \OURS{}-High lie well above the VLM baselines' Pareto frontier in both metrics.} \OURS{} 0.8B, 2B, and 4B reach 44.42, 45.88, and 47.75\% mean mIoU, respectively, improving over the corresponding Qwen3.5 bases by 25.16, 14.61, and 9.61 percentage points. \OURS{} 0.8B also exceeds Qwen3.6-27B in mean mIoU (44.42 versus 43.50\%) while using about 3\% of its parameters.

\parahead{Computing Efficiency.} Figure~\ref{fig:exp_flops} shows that \textbf{\OURS{} and \OURS{}-High also lie well above the VLM baselines' performance--FLOPs Pareto frontier.} We plot the scores in Table~\ref{tab:main_results_llm} against inference FLOPs measured on up to 200 randomly sampled queries per benchmark. \OURS{} 0.8B, 2B, and 4B require 57.41, 184.80, and 209.91 TFLOPs/query, respectively. \OURS{} 0.8B reaches 44.42\% mIoU, compared with 43.50\% for Qwen3.6-27B, at 8.7\% of its mean computation.

\subsection{Ablation Studies}
\label{sec:ablations}
We ablate the loss weights, compare one-to-many assignment with voting against one-to-one matching, and compare IoU-aware with binary presence targets. Appendix~\ref{app:exp_slot_placement} compares in-backbone slots with an external temporal decoder. Appendices~\ref{app:exp_pooling}--\ref{app:exp_voting} study spatial pooling query count, Slot Token count, and raw-score ranking versus Slot Token voting.

\parahead{Loss Weight Ablation.} Table~\ref{tab:exp_weights} compares ten loss-weight ratios on Soccer-GMR, ST-Evidence, LongVALE, and COIN using mIoU and raw-score ranking. Ratios follow boundary:membership:presence, with the boundary weight applied to both endpoint losses. Removing boundary supervision hurts all four datasets: mIoU falls from 19.24 to 0.00 on Soccer-GMR and from 40.48 to 7.89 on LongVALE. Without presence supervision, all four decline, with Soccer-GMR at 1.67. Removing membership supervision improves ST-Evidence but hurts the other three. The presence loss also supervises the shared membership head through interval scores, helping explain the smaller effect of removing frame-level membership supervision. Moderate reweighting gives dataset-dependent gains. Setting $\lambda_{\mathrm{bnd}}{:}\lambda_{\mathrm{mem}}{:}\lambda_{\mathrm{pres}}$ to $0.5{:}1{:}1$ and $1{:}1{:}0.5$ yields the best mIoU on ST-Evidence and LongVALE, respectively; $1{:}1{:}1$ is best on Soccer-GMR and COIN.
\begin{table}[t]
\centering
\caption{\textbf{Loss Weight Ablation.} mIoU (\%) on four datasets. Best values are bold and underlined.}
\label{tab:exp_weights}
\begingroup
\sffamily\fontsize{7.2}{9.5}\selectfont
\setlength{\tabcolsep}{2.5pt}
\renewcommand{\arraystretch}{1.20}
\begin{tabularx}{\columnwidth}{@{}l>{\centering\arraybackslash}X>{\centering\arraybackslash}X>{\centering\arraybackslash}X>{\centering\arraybackslash}X@{}}
\mltoprule
\textcolor{mlInk}{\textbf{Weight ratio}} & Soccer-GMR & ST-Evidence & LongVALE & COIN \\
\midrule[0.4pt]
\textcolor{mlMuted}{0.5:1:1} & 17.7 & \mlbest{43.5} & 37.2 & 31.9 \\
\textcolor{mlMuted}{2:1:1} & 18.1 & 41.8 & 40.6 & 33.1 \\
\textcolor{mlMuted}{1:0.5:1} & 18.8 & 42.2 & 40.1 & 33.4 \\
\textcolor{mlMuted}{1:2:1} & 17.5 & 39.8 & 38.8 & 32.1 \\
\textcolor{mlMuted}{1:1:0.5} & 17.5 & 41.9 & \mlbest{41.6} & 33.1 \\
\textcolor{mlMuted}{1:1:2} & 17.6 & 42.4 & 40.2 & 32.8 \\
\addlinespace[1pt]
\cmidrule{1-5}
\addlinespace[1pt]
\textcolor{mlMuted}{0:1:1} & 0.0 & 22.9 & 7.9 & 16.4 \\
\textcolor{mlMuted}{1:0:1} & 17.6 & 42.9 & 38.6 & 32.1 \\
\textcolor{mlMuted}{1:1:0} & 1.7 & 35.1 & 30.8 & 26.7 \\
\addlinespace[1pt]
\cmidrule{1-5}
\addlinespace[1pt]
\rowcolor{mlOursBg}
\textcolor{mlTeal}{\textbf{1:1:1}} & \mlbest{19.2} & 41.1 & 40.5 & \mlbest{34.9} \\
\mlbottomrule
\end{tabularx}
\endgroup
\end{table}

\parahead{One-to-Many vs. One-to-One Assignment.} Table~\ref{tab:exp_assignment} compares one-to-many assignment with Slot Token voting against one-to-one matching for \OURS{} 0.8B. One-to-many with voting reaches 43.25 mIoU and 41.50 R1@0.5. These results support our choice of one-to-many assignment. Multiple Slot Tokens learn the same event, allowing voting to use agreement among their predictions for candidate selection.
\begin{table}[t]
\centering
\caption{\textbf{One-to-Many vs. One-to-One Assignment.} Average scores (\%). Best values are bold and underlined.}
\label{tab:exp_assignment}
\begingroup
\sffamily\fontsize{7.2}{9.5}\selectfont
\setlength{\tabcolsep}{3pt}\renewcommand{\arraystretch}{1.20}
\begin{tabularx}{\columnwidth}{@{}l*{4}{>{\centering\arraybackslash}X}@{}}
\mltoprule
\textcolor{mlInk}{\textbf{Method}} & mIoU & R1@0.3 & R1@0.5 & R1@0.7 \\
\midrule[0.4pt]
\textcolor{mlMuted}{One-to-one} & 41.71 & 56.85 & 40.13 & 26.17 \\
\addlinespace[1pt]
\cmidrule{1-5}
\addlinespace[1pt]
\rowcolor{mlOursBg}
\textcolor{mlTeal}{\textbf{One-to-many + voting}} & \mlbest{43.25} & \mlbest{58.80} & \mlbest{41.50} & \mlbest{27.35} \\
\mlbottomrule
\end{tabularx}
\endgroup
\end{table}

\parahead{IoU-Aware vs. Binary Presence Targets.} We compare our quality-aware positive presence target $q=0.25+0.75\,\operatorname{IoU}$ with a binary target $q=1$. \OURS{} achieves 43.25 average mIoU compared with 34.19 for $q=1$, a gain of 9.07 points (Table~\ref{tab:exp_presence}). Mean mIoU over the five single-moment settings increases by 13.20 points.
\begin{table}[t]
\centering
\caption{\textbf{IoU-Aware vs. Binary Presence Targets.} mIoU (\%) on four datasets. Best values are bold and underlined.}
\label{tab:exp_presence}
\begingroup
\sffamily\fontsize{7.2}{9.5}\selectfont
\setlength{\tabcolsep}{2pt}
\renewcommand{\arraystretch}{1.20}
\begin{tabularx}{\columnwidth}{@{}l>{\hsize=1.25\hsize\linewidth=\hsize\centering\arraybackslash}X>{\hsize=1.20\hsize\linewidth=\hsize\centering\arraybackslash}X>{\hsize=1.05\hsize\linewidth=\hsize\centering\arraybackslash}X>{\hsize=0.75\hsize\linewidth=\hsize\centering\arraybackslash}X>{\hsize=0.75\hsize\linewidth=\hsize\centering\arraybackslash}X@{}}
\mltoprule
\textcolor{mlInk}{\textbf{Target}} & Soccer-GMR & ST-Evidence & LongVALE & COIN & \textbf{Avg.} \\
\midrule[0.4pt]
\textcolor{mlMuted}{$q=1$} & 13.7 & \mlbest{42.6} & 19.7 & 22.8 & 34.2 \\
\addlinespace[1pt]
\cmidrule{1-6}
\addlinespace[1pt]
\rowcolor{mlOursBg}
\textcolor{mlTeal}{\textbf{\OURS{}}} & \mlbest{19.2} & 41.1 & \mlbest{40.5} & \mlbest{34.9} & \mlbest{43.3} \\
\mlbottomrule
\end{tabularx}
\endgroup
\end{table}

\subsection{Case Studies}
\label{sec:exp_cases}

Figure~\ref{fig:exp_cases} compares \OURS{} 0.8B with its base model Qwen3.5-0.8B, as well as TimeLens2-4B and Qwen3.6-27B.

\parahead{Single-Moment Grounding.} On COIN, \OURS{} localizes the faucet installation with 98.0\% IoU, while all three baselines predict later intervals with no overlap. On ProcObject, \OURS{} identifies the annotated pre-assembly interval of the red Joy-con with 88.6\% IoU, compared with 0.0--22.2\% for the baselines. The base model predicts an earlier interval, while the two larger baselines cover only a short part of the target.

\parahead{Multi-Moment Grounding.} On OMTG-Bench, \OURS{} recovers both studio conversations with 94.3\% IoU, whereas all three baselines miss the first occurrence. On Soccer-GMR, \OURS{} captures both separated clearance periods with 76.6\% IoU, compared with 17.2--20.4\% for the two larger baselines.

\section{Conclusion}
\label{sec:conclusion}

We introduced \OURS{} (Ground Any Moment), a framework that adapts pretrained vision--language models for structured temporal video grounding. Learnable moment slots interact with video and language tokens inside the backbone to predict event boundaries and frame-level membership in parallel. Multi-scale anchor-guided assignment supports events of different durations and repeated occurrences, while IoU-aware supervision aligns candidate confidence with localization quality.
Across nine benchmarks, \OURS{} 0.8B achieves 44.4 average mIoU, surpassing Qwen3.6-27B with about 3\% of its parameters and 8.7\% of its inference FLOPs. IoU-aware confidence supervision improves average mIoU by 9.1 points over binary presence targets. By preserving spatial detail during joint encoding, \OURS{}-High 0.8B reaches 47.9 average mIoU, matching \OURS{} 4B with one-fifth of its parameters.

{
    \small
    \bibliographystyle{plainnat}
    \bibliography{main}
}

\clearpage
\appendix
\section{Implementation Details}
\label{app:implementation}

\subsection{Experimental Settings}
\label{app:training_config}
We run experiments on eight NVIDIA H200 GPUs with 140~GiB of memory each.
We build \OURS{} 0.8B, 2B, and 4B on the pretrained Qwen3.5-0.8B, Qwen3.5-2B, and Qwen3.5-4B backbones, respectively~\citep{qwen2026qwen35}. \OURS{}-High 0.8B also uses Qwen3.5-0.8B. The text query contains at most $Q=512$ tokens.
Following ConCor-1~\citep{Zhang2026VisionLanguageGA}, we replace causal masks with bidirectional masks in the backbone's full-attention layers, while retaining the pretrained causal computation in its linear-attention layers.
The 21 released VLM baselines in Sec.~\ref{sec:experimental_setup} include Qwen3.5-0.8B, Qwen3.5-2B, Qwen3.5-4B, Qwen3.5-9B, and Qwen3.5-27B~\citep{qwen2026qwen35}; Qwen3-VL-2B, Qwen3-VL-4B, and Qwen3-VL-30B-A3B~\citep{Bai2025Qwen3VLTR}; Qwen3.6-27B~\citep{qwen3.6-27b}; and Qwen3.8-27B~\citep{qwen38}. We also evaluate InternVL3.5-4B and InternVL3.5-8B~\citep{wang2025internvl3_5}; Molmo2-4B and Molmo2-8B~\citep{clark2026molmo2openweightsdata}; TimeLens2-2B, TimeLens2-4B, and TimeLens2-8B~\citep{Zhu2026TimeLens2GV}; Marlin-2B~\citep{nemostation2026marlin}; MiMo-V2.6-9B~\citep{mimo2026v26}; GPT-6.1-Terra\footnote{\url{https://developers.openai.com/api/docs/models/gpt-6.1-terra}}; and Gemini-3.8-Flash\footnote{\url{https://aistudio.google.com/docs/models/gemini-3.8-flash}}.
The five detection baselines in Sec.~\ref{sec:experimental_setup} use their released implementations: Moment-DETR~\citep{Lei2021QVHighlightsDM}\footnote{\url{https://github.com/jayleicn/moment_detr}}, CG-DETR~\citep{Moon2023CorrelationguidedQC}\footnote{\url{https://github.com/wjun0830/CGDETR}}, EaTR~\citep{Jang2023KnowingWT}\footnote{\url{https://github.com/jinhyunj/EaTR}}, FlashVTG~\citep{Cao2024FlashVTGFL}\footnote{\url{https://github.com/Zhuo-Cao/FlashVTG}}, and GMR~\citep{Ding2026RetrievingAR}\footnote{\url{https://github.com/dymm9977/generalized-moment-retrieval}}. All use fixed epoch-200 checkpoints.
For the main experiments in Sec.~\ref{sec:main_experiments}, we train \OURS{} for eight epochs and \OURS{}-High for three epochs. We use AdamW with a global batch size of 64, learning rates of $10^{-5}$ for the backbone and $10^{-4}$ for the spatial pooler and prediction heads, and weight decay 0.01. Learning rates follow a cosine schedule with 5\% linear warm-up.
The presence-target ablation in Sec.~\ref{sec:ablations} and the Slot Token count ablation in Appendix~\ref{app:exp_slots} use \OURS{} 0.8B, $R=16$, the eight-dataset mixture, global batch 64, equal loss weights, and three epochs. The loss-weight ablation in Sec.~\ref{sec:ablations} and the spatial pooling query count ablation in Appendix~\ref{app:exp_pooling} also train \OURS{} 0.8B for three epochs.
The loss-weight runs use cached BF16 visual features.
For the Qwen3.5-0.8B SFT baseline in Sec.~\ref{sec:main_experiments}, we use the TimeLens2~\citep{Zhu2026TimeLens2GV} training script to fine-tune the base model for three epochs on the same eight-dataset mixture to generate temporal intervals.

\paragraph{Baseline inference.} We use the following grounding prompt:
\begin{tcolorbox}[
    enhanced,
    title={Temporal Grounding Prompt},
    colback=blue!2!white,
    colframe=black!75,
    colbacktitle=black!75,
    coltitle=white,
    fonttitle=\normalsize\bfseries,
    fontupper=\small\rmfamily,
    arc=2mm,
    boxrule=0.6pt,
    boxsep=0pt,
    left=7pt,right=7pt,top=7pt,bottom=7pt,
    toptitle=4pt,bottomtitle=4pt,
    before skip=6pt,after skip=6pt
]
\raggedright
You are given a video.\par\smallskip
\textbf{Task:} locate the time interval(s) during which this event occurs:\par
\texttt{\detokenize{"{query}"}}\par\smallskip
Answer with ONLY a JSON object, on a single line, in exactly this format:\par
\mbox{\footnotesize\texttt{\detokenize{{"intervals": [[start_seconds, end_seconds]]}}}}\par\smallskip
\textbf{Rules:} list one \texttt{\detokenize{[start_seconds, end_seconds]}} pair for each occurrence, in chronological order; the event may occur zero times, once, or several times, and if it never occurs output \texttt{\detokenize{{"intervals": []}}}. Use numbers in seconds with \texttt{\detokenize{0 <= start_seconds < end_seconds <= {duration:.1f}}}; do not output any text before or after the JSON.
\end{tcolorbox}

\subsection{Datasets}
\label{app:data_composition}

We train on eight datasets: TimeLens-100K~\citep{Zhang2025TimeLensRV}, OMTG-56K~\citep{Xu2026TowardsOT}, LongVALE~\citep{geng2025longvale}, COIN~\citep{tang2019coin}, ActivityNet-Captions~\citep{krishna2017dense}, QVHighlights~\citep{Lei2021QVHighlightsDM}, ProcObject-10K~\citep{guo2025procobject}, and Soccer-GMR~\citep{Ding2026RetrievingAR}.

We evaluate on nine benchmarks: ActivityNet~\citep{krishna2017dense}, QVHighlights~\citep{Lei2021QVHighlightsDM}, LongVALE~\citep{geng2025longvale}, COIN~\citep{tang2019coin}, ProcObject~\citep{guo2025procobject}, OMTG-Bench~\citep{Xu2026TowardsOT}, Soccer-GMR~\citep{Ding2026RetrievingAR}, ST-Evidence-Gen~\citep{wang2026evidence}, and EG-VQA. ActivityNet and QVHighlights use the cleaned temporal annotations from TimeLens-Bench~\citep{Zhang2025TimeLensRV}. We evaluate Soccer-GMR on queries with annotated moments and EG-VQA on its multi-moment subset. We deduplicate the data during preprocessing.

\subsection{Evaluation Metrics}
\label{app:evaluation_metrics}

We follow TimeLens~\citep{Zhang2025TimeLensRV} for single-moment evaluation and TimeLens2~\citep{Zhu2026TimeLens2GV} for multi-moment evaluation.

\subsubsection{Single-Moment Metrics}
\label{app:single_moment_metrics}

\paragraph{mIoU~\citep{Zhang2020SpanbasedLN}.} For $N_s$ single-moment queries, let $g_q$ and $I_q$ denote the ground-truth and top-ranked predicted frame spans for query $q$:
\begin{equation}
    \operatorname{mIoU}
    =N_s^{-1}\sum_q\operatorname{IoU}(I_q,g_q).
\label{eq:single_miou}
\end{equation}

\paragraph{R1@$\tau$~\citep{Zhang2020SpanbasedLN}.} Recall at one is the fraction of single-moment queries whose top-ranked prediction reaches frame-IoU threshold $\tau$:
\begin{equation}
    \operatorname{R1}@\tau
    =N_s^{-1}\sum_q
      \mathbb{1}[\operatorname{IoU}(I_q,g_q)\geq\tau].
\label{eq:single_r1}
\end{equation}

\subsubsection{Multi-Moment Metrics}
\label{app:multi_moment_metrics}

\paragraph{Frame-set union IoU~\citep{Xu2026TowardsOT,Zhu2026TimeLens2GV}.} For a multi-moment query $q$, let $\mathcal{G}_q$ contain its $K_q$ ground-truth frame spans and $\mathcal{P}_q$ its submitted prediction spans. The unions $\bar P_q=\bigcup_{I\in\mathcal{P}_q}I$ and $\bar G_q=\bigcup_{I\in\mathcal{G}_q}I$ contain the frame indices covered by the predictions and ground truth, respectively. Over $N_m$ multi-moment queries, the metrics are
\begin{equation}
\begin{aligned}
    u_q&=\frac{|\bar P_q\cap\bar G_q|}
               {|\bar P_q\cup\bar G_q|},\\
    \operatorname{mIoU}&=N_m^{-1}\sum_q u_q,\\
    \operatorname{R1}@\tau
        &=N_m^{-1}\sum_q\mathbb{1}[u_q\geq\tau].
\end{aligned}
\label{eq:multi_miou}
\end{equation}

\section{Method Details}
\label{app:method_details}
\subsection{Temporal Grid}
\label{app:notations}

For a video of duration $d$, position $t\in\{0,\ldots,T-1\}$ corresponds to the time cell $[td/T,(t+1)d/T)$. All temporal operations exclude padded positions. For a video--query pair, the normalized ground truth is
\begin{equation}
    \mathcal{Y}=\{\bm{g}_j=[g_j^s,g_j^e)\}_{j=1}^{J},
    \qquad 0\leq g_j^s<g_j^e\leq 1,
    \label{eq:gt_set}
\end{equation}
where $J\geq1$ is the number of annotated moments.

Each normalized interval is mapped to a closed integer span $G_j=[a_j,b_j]$ by
\begin{equation}
\begin{aligned}
    a_j&=\operatorname{clip}(\lfloor g_j^s T\rfloor,0,T-1),\\
    b_j&=\operatorname{clip}(\lceil g_j^e T\rceil-1,a_j,T-1).
\end{aligned}
\label{eq:boundary_targets}
\end{equation}
For closed integer spans $I$ and $G$, we define frame intersection-over-union as
\begin{equation}
    \operatorname{IoU}(I,G)
    =\frac{|I\cap G|}{|I\cup G|},
    \qquad |[a,b]|=b-a+1.
    \label{eq:frame_iou}
\end{equation}

\subsection{Slot Token Prediction}
\label{app:model_details}
The backbone jointly encodes video, query, and Slot Tokens according to Eq.~\eqref{eq:joint_encoding}.

\paragraph{Spatial pooling and initialization.} At each temporal position, the pooler takes $\bm{A}_t\in\R^{L\times D}$ and produces $R$ spatial states. Its input is the frozen-encoder features $\bm{X}_t$ in \OURS{} and the contextualized backbone video states in \OURS{}-High. Both models use the same attention and FFN residual structure:
\begin{equation}
\begin{aligned}
    \bar{\bm{A}}_t&=\operatorname{LN}_{\mathrm{in}}(\bm{A}_t),\\
    \bm{U}_t&=\bm{C}
      +\operatorname{MHA}(\bm{C},\bar{\bm{A}}_t,\bar{\bm{A}}_t),\\
    \bm{P}_t&=\bm{U}_t
      +\operatorname{FFN}(\operatorname{LN}_{\mathrm{ffn}}(\bm{U}_t)).
\end{aligned}
\label{eq:spatial_pooler}
\end{equation}

Here $\bar{\bm{A}}_t$ is the layer-normalized input, $\bm{C}$ contains the learned spatial queries, and $\bm{U}_t$ is the intermediate attention-residual state. Pooler parameters are shared across temporal positions. We use eight attention heads and an FFN of hidden width 2048 with GELU.

We initialize attention to uniform spatial weights, the value and output projections to identity, and the final FFN layer to zero. Each initial pooled token is therefore the mean of the normalized spatial features plus its learned query residual. Small, independently initialized queries break symmetry and can learn different spatial summaries.

\paragraph{Frame aggregation.} Both models produce video states $\bm{F}^{(R)}\in\R^{T\times R\times D}$. We average the $R$ states at each temporal position:
\begin{equation}
    \bm{f}_t=\frac{1}{R}\sum_{r=1}^{R}\bm{F}^{(R)}_{t,r},
    \qquad \bm{F}\in\R^{T\times D}.
    \label{eq:temporal_aggregation}
\end{equation}

\paragraph{Independent temporal heads.} Each head $r\in\{\mathrm{s},\mathrm{e},\mathrm{m}\}$ uses its own projections $\bm{q}^{r}_k=\operatorname{norm}(\bm{W}^{r}_{q}\bm{h}_k)$ and $\bm{v}^{r}_t=\operatorname{norm}(\bm{W}^{r}_{v}\bm{f}_t)$, where $\operatorname{norm}$ is $\ell_2$ normalization. With learned log inverse temperature $\xi_r$, the start, end, and membership logits are
\begin{equation}
\begin{aligned}
    S_k(t)&=\exp(\xi_{\mathrm{s}})\langle\bm{q}^{\mathrm{s}}_k,\bm{v}^{\mathrm{s}}_t\rangle,\\
    E_k(t)&=\exp(\xi_{\mathrm{e}})\langle\bm{q}^{\mathrm{e}}_k,\bm{v}^{\mathrm{e}}_t\rangle,\\
    M_k(t)&=\exp(\xi_{\mathrm{m}})\langle\bm{q}^{\mathrm{m}}_k,\bm{v}^{\mathrm{m}}_t\rangle.
\end{aligned}
\label{eq:role_fields}
\end{equation}
The projected dimension is 256, and each inverse temperature $\exp(\xi_r)$ is initialized to 10.

\subsection{Target Assignment}
\label{app:assignment_details}

A pyramid level $\ell$ partitions normalized time into $\ell$ anchors:
\begin{equation}
    A_{\ell,j}=\left[\frac{j}{\ell},\frac{j+1}{\ell}\right),
    \qquad j=0,\ldots,\ell-1.
    \label{eq:pyramid_anchor}
\end{equation}

Anchors are mapped to closed frame spans with Eq.~\eqref{eq:boundary_targets}. The threshold assignment uses $u_k=\max_j\operatorname{IoU}(A_k^{\mathrm{f}},G_j)$ to label Slot Token $k$ positive for $u_k\geq0.5$, ignored for $0.4\leq u_k<0.5$, and negative otherwise. Each positive Slot Token is initially assigned to its highest-overlap ground truth. We then apply Hungarian matching to maximize total anchor--target frame IoU and force each matched Slot Token to be positive with its matched target. For $J\leq K$, this gives every ground-truth moment a distinct positive Slot Token while retaining the other threshold-based positives.

With $K=32$, levels $\ell\in\{1,2,4,8,16\}$ produce 31 anchors; one additional full-video anchor completes the set.

\subsection{Training Objectives}
\label{app:loss_details}
The positive and negative sets $\mathcal{P}$ and $\mathcal{N}$ and assigned target index $\mu(k)$ follow Appendix~\ref{app:assignment_details}.

\paragraph{Boundary supervision.} The start and end heads learn the assigned moment's endpoints from one-hot targets. For each positive Slot Token $k\in\mathcal{P}$,
\begin{equation}
\begin{aligned}
    y^{\mathrm{s}}_{k,t}&=\mathbf{1}[t=a_{\mu(k)}],\\
    y^{\mathrm{e}}_{k,t}&=\mathbf{1}[t=b_{\mu(k)}].
\end{aligned}
\label{eq:boundary_supervision}
\end{equation}
The boundary terms for each Slot Token use binary cross-entropy with logits (BCE):
\begin{equation}
\begin{aligned}
    \ell^{\mathrm{s}}_k&=\frac{1}{T}\sum_{t=0}^{T-1}
      \operatorname{BCE}(S_k(t),y^{\mathrm{s}}_{k,t}),\\
    \ell^{\mathrm{e}}_k&=\frac{1}{T}\sum_{t=0}^{T-1}
      \operatorname{BCE}(E_k(t),y^{\mathrm{e}}_{k,t}).
\end{aligned}
    \label{eq:boundary_bce}
\end{equation}
Let $\mathcal{B}_{+}=\{b:|\mathcal{P}_b|>0\}$ index the batch samples with positive Slot Tokens, and write $\ell^r_{b,k}$ for the loss above in sample $b$. Averaging over positive Slot Tokens within each sample and then over $\mathcal{B}_{+}$ gives the start and end losses and their sum:
\begin{equation}
\begin{aligned}
    \mathcal{L}_{\mathrm{boundary}}
    &=\mathcal{L}_{\mathrm{start}}+\mathcal{L}_{\mathrm{end}}\\
    &=\frac{1}{\max(1,|\mathcal{B}_{+}|)}
      \sum_{b\in\mathcal{B}_{+}}
      \frac{\sum_{k\in\mathcal{P}_b}
        (\ell^{\mathrm{s}}_{b,k}+\ell^{\mathrm{e}}_{b,k})}
        {|\mathcal{P}_b|}.
\end{aligned}
\label{eq:boundary_loss}
\end{equation}

\paragraph{Membership supervision.} The membership head distinguishes frames inside the assigned moment from those outside it. For each positive Slot Token, its binary targets and BCE loss are
\begin{equation}
\begin{aligned}
    y^{\mathrm{m}}_{k,t}
    &=\mathbf{1}[a_{\mu(k)}\leq t\leq b_{\mu(k)}],\\
    \ell^{\mathrm{m}}_k
    &=\frac{1}{T}\sum_{t=0}^{T-1}
      \operatorname{BCE}(M_k(t),y^{\mathrm{m}}_{k,t}).
\end{aligned}
\label{eq:membership_bce}
\end{equation}
Using the same averaging over positive Slot Tokens and samples, we obtain
\begin{equation}
    \mathcal{L}_{\mathrm{membership}}
    =\frac{1}{\max(1,|\mathcal{B}_{+}|)}
      \sum_{b\in\mathcal{B}_{+}}
      \frac{\sum_{k\in\mathcal{P}_b}\ell^{\mathrm{m}}_{b,k}}
           {|\mathcal{P}_b|}.
\label{eq:membership_loss}
\end{equation}

\paragraph{Presence supervision.} Equation~\eqref{eq:quality_target} defines the detached IoU-aware target $q_k$. We apply QFL to the calibrated logit $z_k=\alpha\bar m_k+c$ and confidence $p_k=\sigma(z_k)$. For a completely annotated sample $b$, the loss covers its positive and negative Slot Tokens and is normalized by its positive count:
\begin{equation}
\begin{aligned}
    \ell^{\mathrm{pres}}_k
    &=\operatorname{BCE}(z_k,q_k)|q_k-p_k|^{\gamma},\\
    \mathcal{L}^{(b)}_{\mathrm{presence}}
    &=\frac{\sum_{k\in\mathcal{P}_b\cup\mathcal{N}_b}
              \ell^{\mathrm{pres}}_k}
            {\max(1,|\mathcal{P}_b|)},\qquad \gamma=2.
\end{aligned}
\label{eq:presence_loss}
\end{equation}
For positive-only annotations, the sum includes only $\mathcal{P}_b$ with the same denominator, giving the mean over assigned positive Slot Tokens. Averaging the per-sample losses over the batch yields $\mathcal{L}_{\mathrm{presence}}$.

\subsection{Inference}
\label{app:decoding_details}
Inference decodes one scored interval per Slot Token, then ranks and selects intervals for single- or multi-moment retrieval.

\paragraph{Joint boundary decoding.} We select the start and end frames with the largest sum of boundary logits under the temporal-order constraint:
\begin{equation}
    (s_k,e_k)
    =\underset{0\leq i\leq j<T}{\operatorname{arg\,max}}
      \bigl(S_k(i)+E_k(j)\bigr).
    \label{eq:boundary_decode}
\end{equation}

\paragraph{Interval membership aggregation.} For each predicted span $I_k=[s_k,e_k]$, the mean raw membership logit and presence score are
\begin{equation}
\begin{aligned}
    \bar{m}_k
    &=\frac{\sum_{t=s_k}^{e_k}M_k(t)}
            {e_k-s_k+1},\\
    z_k&=\alpha\bar{m}_k+c,\qquad p_k=\sigma(z_k).
\end{aligned}
\label{eq:presence_decode}
\end{equation}
\paragraph{Linear score-weighted consensus.} Let $u_{ij}=\operatorname{IoU}(I_i,I_j)$ denote the frame IoU between candidates $i$ and $j$. Each other Slot Token with $p_j\geq0.05$ contributes to an average pairwise overlap, weighted by its raw presence score. With $w_j=p_j\mathbf{1}[p_j\geq0.05]$, we use

\begin{equation}
\tilde{p}_i^{\mathrm{linear}}=p_i+\frac{\sum_{j\ne i}w_j u_{ij}}{\sum_{j\ne i}w_j}.
\label{eq:voting_linear}
\end{equation}

The bonus is zero when no other Slot Token meets the score threshold.

\paragraph{Candidate selection.}
Single-moment retrieval returns the highest-ranked candidate. Multi-moment retrieval retains candidates with raw presence $p_i\geq0.2$, applies greedy NMS in descending consensus-score order, suppresses overlaps strictly above frame IoU $0.5$, and returns at most ten intervals.

\paragraph{Conversion to seconds.} We convert each retained closed frame span to a half-open interval in seconds:
\begin{equation}
    I^{\mathrm{sec}}_k
    =\left[\frac{s_k d}{T},
            \frac{(e_k+1)d}{T}\right).
    \label{eq:seconds_decode}
\end{equation}

\subsection{Slot Token Voting Rules}
\label{app:voting_rules}
For candidate intervals $I_i$ with presence scores $p_i$, let $u_{ij}=\operatorname{IoU}(I_i,I_j)$. Raw-score ranking uses $\tilde{p}_i^{\mathrm{raw}}=p_i$. The two-vote and three-vote rules use support from overlapping candidates:
\begin{equation}
h_{ij}=\begin{cases}
p_j u_{ij}^{2}, & j\ne i,\ p_j\geq0.2,\ u_{ij}>0.7,\\
0, & \text{otherwise}.
\end{cases}
\label{eq:voting_support}
\end{equation}
Let $h_{i,(1)}$ and $h_{i,(2)}$ be the largest and second-largest supports from distinct other Slot Tokens, with missing supports set to zero. Two-vote uses the strongest support:
\begin{equation}
\tilde{p}_i^{\mathrm{two}}=p_i+\min\!\left(0.3,\,0.75h_{i,(1)}\right).
\label{eq:voting_two}
\end{equation}
Three-vote adds the second-strongest support at half weight:
\begin{equation}
\tilde{p}_i^{\mathrm{three}}=p_i+\min\!\left(0.3,\,0.75\left[h_{i,(1)}+0.5h_{i,(2)}\right]\right).
\label{eq:voting_three}
\end{equation}
Linear consensus follows Eq.~\eqref{eq:voting_linear}. Squared consensus replaces its weights with $w_j=p_j^2\mathbf{1}[p_j\geq0.05]$, giving higher-confidence supporters more relative weight.

\section{In-Backbone Slots vs. External Temporal Decoder}
\label{app:exp_slot_placement}
\paragraph{Experimental settings.} We compare in-backbone slots with an external temporal decoder using Qwen3.5-0.8B, $K=32$, $R=16$ pre-backbone spatial pooling queries, and the same temporal heads. In-backbone Slot Tokens are jointly encoded with video and language; their final states drive prediction. The external decoder combines learned Slot Token embeddings introduced after the backbone with query-conditioned VLM frame states in the same heads. Both models train on 54,711 OMTG annotations for three epochs with the same initialization, sample order, and optimization. AdamW uses a global batch of 64, backbone learning rate $10^{-5}$, pooler and head learning rates $10^{-4}$, weight decay 0.01, 5\% warm-up, and cosine decay. After each epoch, we evaluate all 320 OMTG-Bench queries using raw-confidence ranking and the selection thresholds in Appendix~\ref{app:decoding_details}.

\begin{figure}[t]
\centering
\includegraphics[width=\columnwidth]{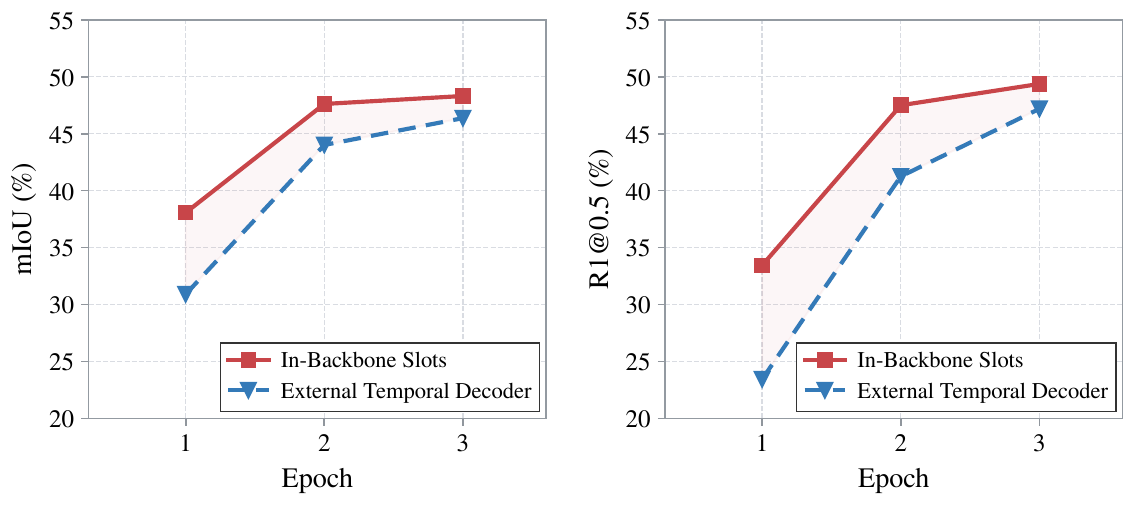}
\caption{\textbf{In-Backbone Slots vs. External Temporal Decoder.} mIoU (left) and R1@0.5 (right) on OMTG-Bench over three training epochs.}
\label{fig:exp_slot_placement}
\end{figure}

\paragraph{Results.} In-backbone slots achieve higher mIoU and R1@0.5 at all three epochs (Fig.~\ref{fig:exp_slot_placement}). After two epochs, they outperform the external decoder trained for three, demonstrating faster learning. The gains are $+7.16$ mIoU and $+10.00$ R1@0.5 points after one epoch, and $+1.94$ and $+2.19$ points after three. Joint contextualization lets Slot Tokens aggregate query-relevant temporal evidence before decoding.

\section{Ablation of Spatial Pooling Query Count}
\label{app:exp_pooling}
\begin{figure}[t]
\centering
\includegraphics[width=\columnwidth]{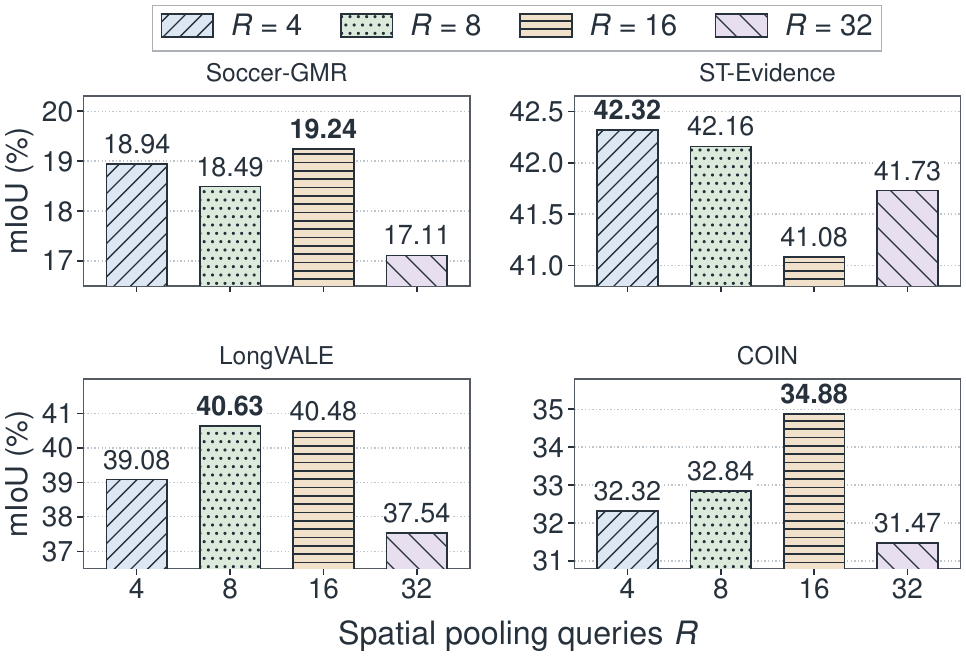}
\caption{\textbf{Ablation of Spatial Pooling Query Count.} mIoU (\%) for different query counts $R$ on four datasets using Qwen3.5-0.8B.}
\label{fig:exp_pooling}
\end{figure}

\paragraph{Experimental settings.} We vary $R\in\{4,8,16,32\}$ spatial pooling queries in \OURS{} 0.8B trained for three epochs and evaluate with raw-score ranking (Fig.~\ref{fig:exp_pooling}).

\paragraph{Results.} Soccer-GMR peaks at $R=16$ with 19.24 mIoU, while ST-Evidence peaks at $R=4$ with 42.32 and varies by 1.24 points over $R\in\{4,8,16\}$. LongVALE favors $R=8$, reaching 40.63 mIoU versus 40.48 at $R=16$, while COIN peaks at $R=16$ with 34.88 versus 32.84 at $R=8$. Each query aggregates features across the full frame, allowing a compact query bank to collect spatial cues for joint video--language encoding. At $R=32$, Soccer-GMR, LongVALE, and COIN reach their lowest mIoU, with drops of 2.13 on Soccer-GMR and 2.94 on LongVALE from $R=16$.

\section{Ablation of Slot Token Count}
\label{app:exp_slots}
\paragraph{Experimental settings.} We vary $K\in\{16,32,64\}$ using the setup in Appendix~\ref{app:training_config}.

\begin{table*}[t]
\centering
\caption{Ablation of Slot Token count: mIoU and R1@0.5 (\%). Best values are bold and underlined.}
\label{tab:app_slots_epoch3_main}
\label{tab:exp_slots}
\label{tab:app_slots_complete_main}
\label{tab:app_slots_miou}
\label{tab:app_slots_r05}
\begingroup
\sffamily\fontsize{6.5}{9.5}\selectfont
\setlength{\tabcolsep}{1.5pt}\renewcommand{\arraystretch}{1.20}
\resizebox{0.98\textwidth}{!}{%
\begin{tabular}{@{}l*{20}{c}@{}}
\mltoprule
 & \multicolumn{8}{c}{\textbf{Multi-moment}} & \multicolumn{2}{c}{\textbf{Mixed}} & \multicolumn{10}{c}{\textbf{Single-moment}} \\
\cmidrule(lr){2-9}\cmidrule(lr){10-11}\cmidrule(lr){12-21}
 & \multicolumn{2}{c}{\parbox[c][17pt][c]{38pt}{\centering\fontsize{6.5}{7.5}\selectfont OMTG}} & \multicolumn{2}{c}{\parbox[c][17pt][c]{38pt}{\centering\fontsize{6.5}{7.5}\selectfont Soccer-GMR}} & \multicolumn{2}{c}{\parbox[c][17pt][c]{38pt}{\centering\fontsize{6.5}{7.5}\selectfont ST-Evidence}} & \multicolumn{2}{c}{\parbox[c][17pt][c]{38pt}{\centering\fontsize{6.5}{7.5}\selectfont \resizebox{38pt}{!}{ProcObject\textsuperscript{multi}}}} & \multicolumn{2}{c}{\parbox[c][17pt][c]{38pt}{\centering\fontsize{6.5}{7.5}\selectfont EG-VQA}} & \multicolumn{2}{c}{\parbox[c][17pt][c]{38pt}{\centering\fontsize{6.5}{7.5}\selectfont ActivityNet}} & \multicolumn{2}{c}{\parbox[c][17pt][c]{38pt}{\centering\fontsize{6.5}{7.5}\selectfont QVHighlights}} & \multicolumn{2}{c}{\parbox[c][17pt][c]{38pt}{\centering\fontsize{6.5}{7.5}\selectfont LongVALE}} & \multicolumn{2}{c}{\parbox[c][17pt][c]{38pt}{\centering\fontsize{6.5}{7.5}\selectfont COIN}} & \multicolumn{2}{c}{\parbox[c][17pt][c]{38pt}{\centering\fontsize{6.5}{7.5}\selectfont \resizebox{38pt}{!}{ProcObject\textsuperscript{single}}}} \\
\cmidrule(lr){2-3}\cmidrule(lr){4-5}\cmidrule(lr){6-7}\cmidrule(lr){8-9}\cmidrule(lr){10-11}\cmidrule(lr){12-13}\cmidrule(lr){14-15}\cmidrule(lr){16-17}\cmidrule(lr){18-19}\cmidrule(lr){20-21}
\textcolor{mlInk}{\textbf{$K$}} & {\fontsize{5.5}{7}\selectfont\mbox{mIoU}} & {\fontsize{5.5}{7}\selectfont\mbox{R1@0.5}} & {\fontsize{5.5}{7}\selectfont\mbox{mIoU}} & {\fontsize{5.5}{7}\selectfont\mbox{R1@0.5}} & {\fontsize{5.5}{7}\selectfont\mbox{mIoU}} & {\fontsize{5.5}{7}\selectfont\mbox{R1@0.5}} & {\fontsize{5.5}{7}\selectfont\mbox{mIoU}} & {\fontsize{5.5}{7}\selectfont\mbox{R1@0.5}} & {\fontsize{5.5}{7}\selectfont\mbox{mIoU}} & {\fontsize{5.5}{7}\selectfont\mbox{R1@0.5}} & {\fontsize{5.5}{7}\selectfont\mbox{mIoU}} & {\fontsize{5.5}{7}\selectfont\mbox{R1@0.5}} & {\fontsize{5.5}{7}\selectfont\mbox{mIoU}} & {\fontsize{5.5}{7}\selectfont\mbox{R1@0.5}} & {\fontsize{5.5}{7}\selectfont\mbox{mIoU}} & {\fontsize{5.5}{7}\selectfont\mbox{R1@0.5}} & {\fontsize{5.5}{7}\selectfont\mbox{mIoU}} & {\fontsize{5.5}{7}\selectfont\mbox{R1@0.5}} & {\fontsize{5.5}{7}\selectfont\mbox{mIoU}} & {\fontsize{5.5}{7}\selectfont\mbox{R1@0.5}} \\
\midrule[0.4pt]
\textcolor{mlTeal}{\textbf{32}} & \mlbest{50.78} & \mlbest{48.75} & \mlbest{19.24} & 9.56 & \mlsecond{41.08} & \mlbest{31.71} & \mlsecond{59.89} & \mlbest{64.95} & \mlbest{43.62} & 39.33 & 37.25 & 36.31 & \mlbest{60.01} & \mlbest{63.14} & 40.48 & 41.86 & \mlsecond{34.88} & \mlsecond{36.50} & \mlbest{45.28} & 42.93 \\
16 & \mlsecond{49.10} & 45.94 & 16.55 & \mlsecond{10.85} & 40.78 & \mlsecond{31.10} & 59.78 & \mlsecond{64.22} & 43.05 & \mlsecond{40.19} & \mlsecond{37.71} & \mlsecond{36.56} & 58.41 & 61.97 & \mlsecond{42.08} & \mlsecond{43.70} & 34.37 & 35.55 & 44.51 & \mlbest{44.91} \\
64 & 48.36 & \mlsecond{46.25} & \mlsecond{17.04} & \mlbest{11.58} & \mlbest{41.55} & \mlsecond{31.10} & \mlbest{60.54} & \mlbest{64.95} & \mlsecond{43.55} & \mlbest{40.78} & \mlbest{38.54} & \mlbest{38.29} & \mlsecond{58.98} & \mlsecond{62.10} & \mlbest{42.45} & \mlbest{44.30} & \mlbest{34.92} & \mlbest{36.58} & \mlsecond{44.69} & \mlsecond{43.42} \\
\mlbottomrule
\end{tabular}}
\endgroup
\end{table*}

\paragraph{Results.} In Table~\ref{tab:exp_slots}, increasing $K$ from 32 to 64 improves mIoU by 1.97 points on LongVALE, 0.47 on ST-Evidence, and 0.04 on COIN; Soccer-GMR peaks at $K=32$ with 19.24 mIoU. $K=64$ leads R1@0.5 on Soccer-GMR, LongVALE, and COIN, while $K=32$ leads on ST-Evidence. One-to-many supervision allows several Slot Tokens to learn the same event, providing alternative boundaries for ranking even when only one moment is returned.

\section{Ablation of Training Epochs}
\label{app:exp_epochs}
\paragraph{Experimental settings.} We evaluate \OURS{} 0.8B, 2B, and 4B after each epoch of their eight-epoch training runs under the setup in Sec.~\ref{sec:experimental_setup}. All three models use the same training mixture and global batch size.

\begin{figure}[t]
\centering
\includegraphics[width=\columnwidth]{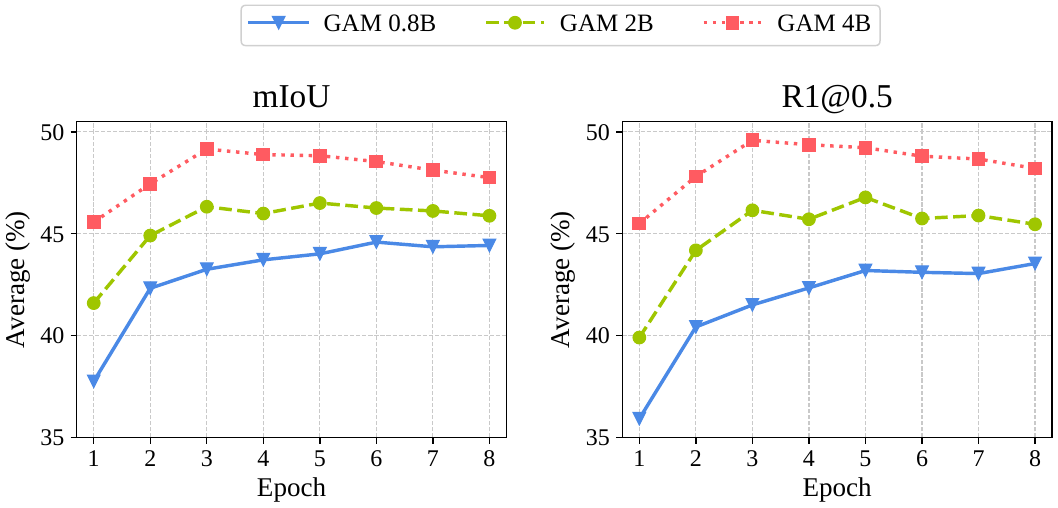}
\caption{\textbf{Ablation of Training Epochs.} Average mIoU (left) and R1@0.5 (right).}
\label{fig:exp_epochs}
\end{figure}

\paragraph{Results.} Larger models reach peak grounding performance in fewer training steps (Fig.~\ref{fig:exp_epochs}). \OURS{} 4B and 2B achieve their highest average mIoU and R1@0.5 at epochs 3 and 5, respectively. The 0.8B model benefits from a longer training schedule: its mIoU peaks at epoch 6 and R1@0.5 at epoch 8. From epoch 3 to 8, it gains 1.17 mIoU and 2.03 R1@0.5 points, while the larger models decline slightly after their peaks.

\section{Raw Scores vs. Slot Token Voting}
\label{app:exp_voting}
\paragraph{Experimental settings.} We compare raw scores, two-vote, three-vote, linear consensus, and squared consensus for \OURS{} 0.8B and 2B after eight training epochs. We apply each rule in Appendix~\ref{app:voting_rules} to the same 32 candidates per query before candidate selection.

\begin{table*}[t]
\centering
\caption{Raw scores vs. Slot Token voting: mIoU (\%). Bold, underlined values mark the best results within each model.}
\label{tab:voting_ep8_miou}
\label{tab:exp_voting}
\begingroup
\sffamily\fontsize{6.5}{9}\selectfont
\setlength{\tabcolsep}{2pt}\renewcommand{\arraystretch}{1.13}
\begin{tabular*}{\textwidth}{@{\extracolsep{\fill}}llrrrrrrrrrr@{}}
\mltoprule
 & & \multicolumn{5}{c}{\textbf{Single-moment}} & \multicolumn{5}{c}{\textbf{Multi-moment}} \\
\cmidrule(lr){3-7}\cmidrule(lr){8-12}
Size & Scoring & ANet & QVH & LongVALE & COIN & Proc.$^s$ & OMTG & Soccer-GMR & ST-Evidence & Proc.$^m$ & EG-VQA \\
\midrule
0.8B & Raw scores & 39.21 & 59.46 & 43.21 & 36.93 & 42.06 & 50.99 & \mlsecond{22.69} & 41.06 & \mlsecond{59.99} & 43.21 \\
 & Two-vote & 39.21 & 59.73 & 43.55 & 37.18 & 42.94 & \mlsecond{51.16} & \mlsecond{22.69} & \mlsecond{41.36} & \mlsecond{59.99} & 43.31 \\
 & Three-vote & 39.22 & 59.87 & 43.61 & 37.14 & \mlsecond{43.41} & 51.10 & \mlsecond{22.69} & \mlsecond{41.36} & 59.98 & \mlbest{43.33} \\
 & Linear consensus & \mlbest{39.33} & \mlbest{60.46} & \mlsecond{44.04} & \mlbest{37.84} & \mlbest{43.81} & \mlbest{51.17} & 22.67 & \mlbest{41.63} & \mlbest{60.01} & 43.29 \\
 & Squared consensus & \mlsecond{39.29} & \mlsecond{60.39} & \mlbest{44.10} & \mlsecond{37.83} & 43.28 & 51.13 & \mlbest{22.81} & 41.27 & 59.95 & \mlsecond{43.32} \\
\addlinespace[2pt]
\cmidrule{1-12}
\addlinespace[2pt]
2B & Raw scores & 41.14 & 60.42 & 47.09 & 40.33 & 43.06 & \mlsecond{51.41} & 27.65 & \mlbest{40.99} & 59.71 & 41.36 \\
 & Two-vote & \mlsecond{41.27} & 60.63 & 47.24 & 40.83 & 43.33 & 51.32 & \mlsecond{27.78} & 40.85 & 59.76 & \mlbest{41.52} \\
 & Three-vote & \mlbest{41.30} & 60.67 & 47.26 & 40.88 & 42.83 & 51.34 & \mlbest{27.79} & 40.82 & \mlbest{59.81} & \mlbest{41.52} \\
 & Linear consensus & 41.15 & \mlsecond{60.91} & \mlbest{47.57} & \mlbest{41.23} & \mlbest{46.77} & \mlbest{51.42} & 27.70 & \mlsecond{40.88} & \mlsecond{59.77} & \mlsecond{41.40} \\
 & Squared consensus & 41.19 & \mlbest{61.02} & \mlsecond{47.52} & \mlsecond{41.22} & \mlsecond{46.63} & 51.36 & 27.70 & 40.85 & 59.76 & \mlsecond{41.40} \\
\mlbottomrule
\end{tabular*}
\endgroup
\end{table*}

\paragraph{Results.} For \OURS{} 0.8B, linear consensus improves mIoU over raw scores by 0.83 points on LongVALE and 0.91 on COIN, exceeding the gains from two-vote and three-vote. Soccer-GMR changes little, from 22.69 to 22.67. For \OURS{} 2B, linear consensus improves LongVALE, COIN, and single-moment ProcObject by 0.48, 0.90, and 3.71 points, respectively (Table~\ref{tab:voting_ep8_miou}). The best scoring rule varies by dataset: squared consensus reaches the highest LongVALE mIoU for \OURS{} 0.8B at 44.10, while raw scores remain best on ST-Evidence for \OURS{} 2B.

\section{2 vs. 4 FPS for VLM Baselines}
\label{app:exp_4fps}
\paragraph{Experimental settings.} We compare Qwen3.5-0.8B, TimeLens2-2B, TimeLens2-4B, and Qwen3.6-27B at 2 and 4 fps using the same checkpoints, prompts, and frame and pixel budgets.

\begin{table}[t]
\centering
\caption{\textbf{Sampling Rate.} Performance (\%) at 2 and 4 fps. $\Delta=\text{4 fps}-\text{2 fps}$, in percentage points.}
\label{tab:app_4fps_average}
\begingroup
\sffamily\fontsize{7.5}{9.5}\selectfont
\setlength{\tabcolsep}{2pt}\renewcommand{\arraystretch}{1.20}
\begin{tabular*}{\columnwidth}{@{\extracolsep{\fill}}lrrrrrr@{}}
\mltoprule
 & \multicolumn{3}{c}{\textbf{Avg. mIoU}} & \multicolumn{3}{c}{\textbf{Avg. R1@0.5}} \\
\cmidrule(lr){2-4}\cmidrule(lr){5-7}
Model & 2 fps & 4 fps & $\Delta$ & 2 fps & 4 fps & $\Delta$ \\
\midrule
Qwen3.5-0.8B & 19.26 & 17.26 & $-2.00$ & 17.59 & 15.41 & $-2.18$ \\
TimeLens2-2B & 37.30 & 36.82 & $-0.48$ & 35.20 & 35.24 & $+0.04$ \\
TimeLens2-4B & 41.74 & 41.63 & $-0.11$ & 40.90 & 40.82 & $-0.08$ \\
Qwen3.6-27B & 43.50 & 43.69 & $+0.19$ & 43.54 & 44.35 & $+0.81$ \\
\mlbottomrule
\end{tabular*}
\endgroup
\end{table}

\begin{table*}[t]
\centering
\caption{\textbf{Sampling Rate by Benchmark.} mIoU and R1@0.5 (\%) at 2 and 4 fps. $\Delta=\text{4 fps}-\text{2 fps}$, in percentage points.}
\label{tab:app_4fps_detailed}
\begingroup
\sffamily\fontsize{6.5}{9.5}\selectfont
\setlength{\tabcolsep}{1.2pt}\renewcommand{\arraystretch}{1.18}
\newcommand{\mlfpsdataset}[1]{\multicolumn{2}{c}{\parbox[c][17pt][c]{38pt}{\centering\fontsize{6.5}{7.5}\selectfont #1}}}
\resizebox{0.95\textwidth}{!}{%
\begin{tabular}{@{}>{\fontsize{6}{8}\selectfont\raggedright\arraybackslash}m{60pt}>{\fontsize{6}{8}\selectfont\centering\arraybackslash}m{30pt}*{20}{c}!{{\color{mlBlue}\vrule width 0.45pt}}*{2}{c}@{}}
\mltoprule
 & & \multicolumn{10}{c}{\textbf{Multi-moment}} & \multicolumn{10}{c}{\textbf{Single-moment}} & \multicolumn{2}{c}{} \\
\cmidrule(lr){3-12}\cmidrule(lr){13-22}
 & & \mlfpsdataset{OMTG} & \mlfpsdataset{Soccer-GMR} & \mlfpsdataset{ST-Evidence} & \mlfpsdataset{\resizebox{38pt}{!}{ProcObject\textsuperscript{multi}}} & \mlfpsdataset{EG-VQA} & \mlfpsdataset{ActivityNet} & \mlfpsdataset{QVHighlights} & \mlfpsdataset{LongVALE} & \mlfpsdataset{COIN} & \mlfpsdataset{\resizebox{38pt}{!}{ProcObject\textsuperscript{single}}} & \multicolumn{2}{!{{\color{mlBlue}\vrule width 0.45pt}}c@{}}{\cellcolor{mlBlue!12}\parbox[c][17pt][c]{38pt}{\centering\fontsize{6.5}{7.5}\selectfont\textcolor{black}{\textbf{Avg.}}}} \\
\cmidrule(lr){3-4}\cmidrule(lr){5-6}\cmidrule(lr){7-8}\cmidrule(lr){9-10}\cmidrule(lr){11-12}\cmidrule(lr){13-14}\cmidrule(lr){15-16}\cmidrule(lr){17-18}\cmidrule(lr){19-20}\cmidrule(lr){21-22}\cmidrule(lr){23-24}
\textcolor{mlInk}{\textbf{Model}} & \textcolor{mlInk}{\textbf{Sampling}} & {\fontsize{5.5}{7}\selectfont mIoU} & {\fontsize{5.3}{7}\selectfont\mbox{R1@0.5}} & {\fontsize{5.5}{7}\selectfont mIoU} & {\fontsize{5.3}{7}\selectfont\mbox{R1@0.5}} & {\fontsize{5.5}{7}\selectfont mIoU} & {\fontsize{5.3}{7}\selectfont\mbox{R1@0.5}} & {\fontsize{5.5}{7}\selectfont mIoU} & {\fontsize{5.3}{7}\selectfont\mbox{R1@0.5}} & {\fontsize{5.5}{7}\selectfont mIoU} & {\fontsize{5.3}{7}\selectfont\mbox{R1@0.5}} & {\fontsize{5.5}{7}\selectfont mIoU} & {\fontsize{5.3}{7}\selectfont\mbox{R1@0.5}} & {\fontsize{5.5}{7}\selectfont mIoU} & {\fontsize{5.3}{7}\selectfont\mbox{R1@0.5}} & {\fontsize{5.5}{7}\selectfont mIoU} & {\fontsize{5.3}{7}\selectfont\mbox{R1@0.5}} & {\fontsize{5.5}{7}\selectfont mIoU} & {\fontsize{5.3}{7}\selectfont\mbox{R1@0.5}} & {\fontsize{5.5}{7}\selectfont mIoU} & {\fontsize{5.3}{7}\selectfont\mbox{R1@0.5}} & \cellcolor{mlBlue!12}{\fontsize{5.5}{7}\selectfont mIoU} & \cellcolor{mlBlue!12}{\fontsize{5.3}{7}\selectfont\mbox{R1@0.5}} \\
\midrule[0.4pt]
\multirow{3}{60pt}{\textcolor{mlMuted}{Qwen3.5-0.8B}} & 2 fps & 17.81 & 16.56 & 2.07 & 0.74 & 20.71 & 12.20 & 11.68 & 12.99 & 13.42 & 13.14 & 26.05 & 24.39 & 42.23 & 44.06 & 13.13 & 11.42 & 19.61 & 17.84 & 25.89 & 22.58 & \cellcolor{mlBlue!4}19.26 & \cellcolor{mlBlue!4}17.59 \\
 & 4 fps & 15.00 & 12.19 & 1.67 & 0.37 & 21.81 & 14.63 & 7.25 & 8.33 & 13.51 & 13.38 & 25.18 & 24.08 & 38.25 & 38.09 & 11.00 & 9.32 & 18.03 & 16.05 & 20.88 & 17.62 & \cellcolor{mlBlue!4}17.26 & \cellcolor{mlBlue!4}15.41 \\
 & $\Delta$ & $-2.81$ & $-4.38$ & $-0.40$ & $-0.37$ & $+1.09$ & $+2.44$ & $-4.44$ & $-4.66$ & $+0.09$ & $+0.24$ & $-0.87$ & $-0.31$ & $-3.99$ & $-5.97$ & $-2.12$ & $-2.09$ & $-1.58$ & $-1.79$ & $-5.02$ & $-4.96$ & \cellcolor{mlBlue!4}$-2.00$ & \cellcolor{mlBlue!4}$-2.18$ \\
\addlinespace[2pt]
\midrule[0.4pt]
\multirow{3}{60pt}{\textcolor{mlMuted}{TimeLens2-2B}} & 2 fps & 38.68 & 38.12 & 7.97 & 2.21 & 41.42 & 34.76 & 37.81 & 32.60 & 35.09 & 31.58 & 47.71 & 50.17 & 65.62 & 71.25 & 37.94 & 37.15 & 27.88 & 24.88 & 32.88 & 29.28 & \cellcolor{mlBlue!4}37.30 & \cellcolor{mlBlue!4}35.20 \\
 & 4 fps & 39.49 & 40.62 & 7.14 & 2.02 & 39.07 & 32.93 & 33.55 & 27.21 & 33.21 & 29.57 & 51.05 & 54.38 & 66.17 & 72.23 & 38.60 & 38.26 & 28.75 & 26.87 & 31.13 & 28.29 & \cellcolor{mlBlue!4}36.82 & \cellcolor{mlBlue!4}35.24 \\
 & $\Delta$ & $+0.82$ & $+2.50$ & $-0.83$ & $-0.18$ & $-2.35$ & $-1.83$ & $-4.26$ & $-5.39$ & $-1.87$ & $-2.01$ & $+3.34$ & $+4.21$ & $+0.55$ & $+0.97$ & $+0.66$ & $+1.10$ & $+0.87$ & $+1.99$ & $-1.74$ & $-0.99$ & \cellcolor{mlBlue!4}$-0.48$ & \cellcolor{mlBlue!4}$+0.04$ \\
\addlinespace[2pt]
\midrule[0.4pt]
\multirow{3}{60pt}{\textcolor{mlMuted}{TimeLens2-4B}} & 2 fps & 55.70 & 58.13 & 9.17 & 2.39 & 43.64 & 42.07 & 35.94 & 31.13 & 38.61 & 35.92 & 55.17 & 58.61 & 68.72 & 74.50 & 43.80 & 44.54 & 34.93 & 34.40 & 31.68 & 27.30 & \cellcolor{mlBlue!4}41.74 & \cellcolor{mlBlue!4}40.90 \\
 & 4 fps & 56.80 & 60.94 & 9.88 & 4.04 & 42.03 & 36.59 & 34.48 & 29.17 & 38.02 & 35.88 & 56.92 & 60.88 & 69.77 & 75.54 & 44.23 & 45.14 & 34.77 & 34.49 & 29.40 & 25.56 & \cellcolor{mlBlue!4}41.63 & \cellcolor{mlBlue!4}40.82 \\
 & $\Delta$ & $+1.10$ & $+2.81$ & $+0.71$ & $+1.65$ & $-1.61$ & $-5.49$ & $-1.46$ & $-1.96$ & $-0.59$ & $-0.04$ & $+1.75$ & $+2.27$ & $+1.05$ & $+1.04$ & $+0.43$ & $+0.60$ & $-0.16$ & $+0.10$ & $-2.28$ & $-1.74$ & \cellcolor{mlBlue!4}$-0.11$ & \cellcolor{mlBlue!4}$-0.08$ \\
\addlinespace[2pt]
\midrule[0.4pt]
\multirow{3}{60pt}{\textcolor{mlMuted}{Qwen3.6-27B}} & 2 fps & 60.38 & 67.81 & 14.82 & 6.80 & 42.55 & 39.02 & 44.74 & 42.65 & 39.88 & 37.97 & 52.85 & 56.49 & 63.25 & 68.33 & 43.60 & 44.47 & 37.78 & 39.14 & 35.11 & 32.75 & \cellcolor{mlBlue!4}43.50 & \cellcolor{mlBlue!4}43.54 \\
 & 4 fps & 62.19 & 71.25 & 13.33 & 6.07 & 42.42 & 40.24 & 45.01 & 43.38 & 39.54 & 37.40 & 54.11 & 58.45 & 63.51 & 69.50 & 44.12 & 44.57 & 37.99 & 39.41 & 34.67 & 33.25 & \cellcolor{mlBlue!4}43.69 & \cellcolor{mlBlue!4}44.35 \\
 & $\Delta$ & $+1.81$ & $+3.44$ & $-1.49$ & $-0.74$ & $-0.13$ & $+1.22$ & $+0.27$ & $+0.74$ & $-0.34$ & $-0.56$ & $+1.26$ & $+1.96$ & $+0.26$ & $+1.17$ & $+0.52$ & $+0.11$ & $+0.21$ & $+0.26$ & $-0.44$ & $+0.50$ & \cellcolor{mlBlue!4}$+0.19$ & \cellcolor{mlBlue!4}$+0.81$ \\
\mlbottomrule
\end{tabular}
}
\endgroup
\end{table*}

\paragraph{Results.} Increasing the VLM baselines' sampling rate from 2 to 4 fps produces both gains and declines across models and benchmarks (Tables~\ref{tab:app_4fps_average} and~\ref{tab:app_4fps_detailed}). Qwen3.6-27B gains 0.19 average mIoU and 0.81 average R1@0.5 points, while Qwen3.5-0.8B loses 2.00 and 2.18 points, respectively. Some benchmark-level drops are substantial: Qwen3.5-0.8B loses 3.99 mIoU and 5.97 R1@0.5 points on QVHighlights. Both TimeLens2 models change by less than 0.5 points on average in either metric, but TimeLens2-4B loses 5.49 R1@0.5 points on ST-Evidence.

\section{Unfreezing the Vision Transformer}
\label{app:vit_unfreezing}
\paragraph{Experimental settings.} We train \OURS{}-High 0.8B for three epochs on the same eight-dataset mixture with the vision transformer (ViT) frozen or unfrozen. Both variants use post-backbone pooling and the same Slot Token voting rule as in Table~\ref{tab:main_results}.

\paragraph{Results.} With the ViT unfrozen, mIoU is lower in all ten settings and falls from 47.9 to 46.8 on average. Average R1@0.5 falls from 48.0 to 47.3 (Table~\ref{tab:app_vit_unfreezing}).

\begin{table*}[t]
\centering
\caption{\textbf{Unfreezing the ViT.} Grounding performance (\%) on nine benchmarks. Avg.\ is the mean over ten settings. Bold, underlined scores mark column bests, including ties.}
\label{tab:app_vit_unfreezing}
\begingroup
\sffamily\fontsize{6.5}{8.5}\selectfont
\setlength{\tabcolsep}{1.4pt}\renewcommand{\arraystretch}{1.18}
\newcommand{\vitmetrics}{mIoU & R1@0.5}
\resizebox{\textwidth}{!}{%
\begin{tabular}{@{}ll*{20}{r}!{{\color{mlBlue}\vrule width 0.45pt}}rr@{}}
\mltoprule
 & & \multicolumn{10}{c}{\textbf{Multi-moment}} & \multicolumn{10}{c}{\textbf{Single-moment}} & \multicolumn{2}{c}{} \\
\cmidrule(lr){3-12}\cmidrule(lr){13-22}
 & & \multicolumn{2}{c}{OMTG} & \multicolumn{2}{c}{Soccer-GMR} & \multicolumn{2}{c}{ST-Evidence} & \multicolumn{2}{c}{ProcObject\textsuperscript{multi}} & \multicolumn{2}{c}{EG-VQA} & \multicolumn{2}{c}{ActivityNet} & \multicolumn{2}{c}{QVHighlights} & \multicolumn{2}{c}{LongVALE} & \multicolumn{2}{c}{COIN} & \multicolumn{2}{c}{ProcObject\textsuperscript{single}} & \multicolumn{2}{c}{\textbf{Avg.}} \\
\cmidrule(lr){3-4}\cmidrule(lr){5-6}\cmidrule(lr){7-8}\cmidrule(lr){9-10}\cmidrule(lr){11-12}\cmidrule(lr){13-14}\cmidrule(lr){15-16}\cmidrule(lr){17-18}\cmidrule(lr){19-20}\cmidrule(lr){21-22}\cmidrule(lr){23-24}
\textbf{Model} & \textbf{ViT} & \vitmetrics & \vitmetrics & \vitmetrics & \vitmetrics & \vitmetrics & \vitmetrics & \vitmetrics & \vitmetrics & \vitmetrics & \vitmetrics & \vitmetrics \\
\midrule
Qwen3.5-0.8B~\citep{qwen2026qwen35} (Base) & -- & 17.8 & 16.6 & 2.1 & 0.7 & 20.7 & 12.2 & 11.7 & 13.0 & 13.4 & 13.1 & 26.1 & 24.4 & 42.2 & 44.1 & 13.1 & 11.4 & 19.6 & 17.8 & 25.9 & 22.6 & 19.3 & 17.6 \\
\OURS{} 0.8B & Frozen & 51.2 & 51.3 & \mlbest{22.7} & \mlbest{15.8} & 41.6 & 33.5 & 60.0 & 64.5 & 43.3 & 38.7 & 39.3 & 38.9 & 60.5 & 63.0 & 44.0 & 46.2 & 37.8 & 40.1 & 43.8 & 43.4 & 44.4 & 43.5 \\
\addlinespace[2pt]
\OURS{}-High 0.8B & Frozen & \mlbest{56.5} & 57.5 & 19.9 & 11.2 & \mlbest{43.6} & \mlbest{37.8} & \mlbest{60.4} & 64.7 & \mlbest{47.5} & \mlbest{46.0} & \mlbest{47.8} & \mlbest{50.2} & \mlbest{64.5} & \mlbest{69.1} & \mlbest{53.0} & \mlbest{57.0} & \mlbest{39.3} & \mlbest{41.8} & \mlbest{46.2} & \mlbest{44.7} & \mlbest{47.9} & \mlbest{48.0} \\
\OURS{}-High 0.8B & Unfrozen & 55.6 & \mlbest{59.7} & 16.0 & 8.1 & 43.1 & \mlbest{37.8} & 60.3 & \mlbest{65.4} & 47.1 & 45.6 & 46.9 & 48.8 & 64.0 & 68.9 & 52.4 & 56.0 & 38.0 & 40.3 & 44.1 & 42.4 & 46.8 & 47.3 \\
\mlbottomrule
\end{tabular}%
}
\endgroup
\end{table*}

\end{document}